\documentclass[10pt,journal,compsoc]{IEEEtran}
\IEEEoverridecommandlockouts
\usepackage[nocompress]{cite}
\usepackage{amsmath,amssymb,amsfonts}
\usepackage{algorithmic}
\usepackage{graphicx}
\usepackage{textcomp}
\usepackage{xcolor}
\usepackage{booktabs}
\usepackage{makecell}
\usepackage{multirow}
\usepackage{subfigure}
\usepackage[normalem]{ulem}
\usepackage{microtype}
\usepackage{hyperref}
\usepackage{url}
\usepackage{placeins}
\usepackage{float}
\usepackage{wrapfig}
\usepackage{tabularx}
\usepackage{orcidlink}
\def\BibTeX{{\rm B\kern-.05em{\sc i\kern-.025em b}\kern-.08em
    T\kern-.1667em\lower.7ex\hbox{E}\kern-.125emX}}
\definecolor{myBlue}{RGB}{0,0,255}
\newcommand{\bestval}[1]{\textbf{\textcolor{red}{#1}}}
\newcommand{\secondval}[1]{\textcolor{myBlue}{\uline{#1}}}
\begin{document}
	
\AddToHookNext{shipout/foreground}{%
	\put(0pt,-32pt){%
		\makebox[\paperwidth][c]{%
			\parbox{0.8\paperwidth}{\centering\normalfont\footnotesize
				This work has been submitted to the IEEE for possible publication.\\
				Copyright may be transferred without notice, after which this version may no longer be accessible.%
			}%
		}%
	}%
}

\title{Bridging Temporal Priors and Spatial Dependencies for Urban Computing: Graph Adaptation of Time-Series Foundation Models}

\author{Jinghong~Xu\,\orcidlink{0009-0007-6135-0265},
	Shengdong~Du\textsuperscript{*}\,\orcidlink{0000-0001-8035-405X},
	Xiuwen~Yi\,\orcidlink{0000-0003-2703-6794},
	Jie~Hu\,\orcidlink{0000-0002-0587-380X},
	Yan~Yang\,\orcidlink{0000-0002-6134-6094},
	Junbo~Zhang\,\orcidlink{0000-0001-5947-1374},~\IEEEmembership{Senior~Member,~IEEE,}
	Tianrui~Li\,\orcidlink{0000-0001-7780-104X},~\IEEEmembership{Senior~Member,~IEEE,}
	and~Yu~Zheng\,\orcidlink{0009-0002-4515-0080},~\IEEEmembership{Fellow,~IEEE}%
	\IEEEcompsocitemizethanks{%
		\IEEEcompsocthanksitem J. Xu, S. Du, X. Yi, J. Hu, Y. Yang, T. Li, and Y. Zheng are with the School of Computing and Artificial Intelligence, Southwest Jiaotong University, Chengdu 611756, China.
		\IEEEcompsocthanksitem J. Xu, S. Du, X. Yi, J. Hu, Y. Yang, and T. Li are also with the Engineering Research Center of Sustainable Urban Intelligent Transportation, Ministry of Education, Chengdu 611756, China. E-mail: xjh@my.swjtu.edu.cn, \{sddu,xiuwenyi,jiehu,yyang,trli\}@swjtu.edu.cn.
		\IEEEcompsocthanksitem J. Zhang is with JD iCity, JD Technology, Beijing 100176, China. E-mail: msjunbozhang@outlook.com.
		\IEEEcompsocthanksitem Y. Zheng is also with the School of Artificial Intelligence, Beijing University of Posts and Telecommunications, Beijing 100876, China, and Xidian University, Xi'an 710126, China. E-mail: msyuzheng@outlook.com.}%
	\thanks{\textsuperscript{*}Corresponding author:
		Shengdong Du (e-mail: sddu@swjtu.edu.cn).}}

\IEEEtitleabstractindextext{%
\begin{abstract}
In urban computing, recent spatio-temporal foundation models (STFMs) have demonstrated strong transferability and forecasting capabilities in both zero-shot and few-shot settings. However, these models typically require large-scale spatio-temporal pre-training and substantial computational resources. Moreover, spatial dependencies are often highly domain-specific, making it difficult for a pre-trained spatio-temporal backbone to generalize across heterogeneous spatial structures. To address these limitations, we propose Graft, a framework that integrates lightweight graph adaptation into frozen time-series foundation models (TSFMs), extending them to downstream spatio-temporal forecasting without modifying the foundation backbone. Specifically, Graft extracts latent forecast tokens from the frozen TSFM while constructing temporally aligned relational graph tokens from historical observations, node attributes, and target-domain graph structures. The graph tokens are projected into the forecast-token space and adaptively integrated with the forecast tokens through gated temporal-graph fusion. We further develop a causal-mediated graph adapter (CMGA) that models hierarchical graph dependencies and dynamically injects graph-structured corrections into the temporal representations. Experiments on seven spatio-temporal forecasting benchmarks show that Graft achieves competitive few-shot forecasting performance, while substantially reducing GPU memory consumption compared with full TSFM fine-tuning. Additional experiments on multivariate time-series anomaly detection further demonstrate the applicability of the proposed graph adaptation design to inter-variable dependency graphs.
\end{abstract}

\begin{IEEEkeywords}
Spatio-temporal forecasting, Time-series foundation model, Graph adaptation, Cross-task generalization
\end{IEEEkeywords}
}

\maketitle

\section{Introduction}
Spatio-temporal forecasting is a fundamental task in urban computing, supporting a wide range of real-world applications, including traffic management, environmental monitoring, and urban energy management \cite{b1,b2}. In recent years, research on spatio-temporal forecasting has increasingly focused on improving both predictive accuracy and generalization across diverse cities, sensing networks, and application scenarios \cite{b3,b4}. This trend has motivated a new line of research on pre-trained time-series foundation models (TSFMs) and spatio-temporal foundation models (STFMs), which aim to move beyond dataset-specific architectures and provide more transferable priors for downstream forecasting tasks. Representative STFMs, such as UniST, OpenCity, and FactoST, have demonstrated that large-scale pre-training can substantially improve cross-domain generalization and forecasting performance in both zero-shot and few-shot settings \cite{b5}--\cite{b7}.

\begin{figure}[t]
	\centering
	\includegraphics[
	trim=0 690 350 0,
	clip,
	width=\linewidth
	]{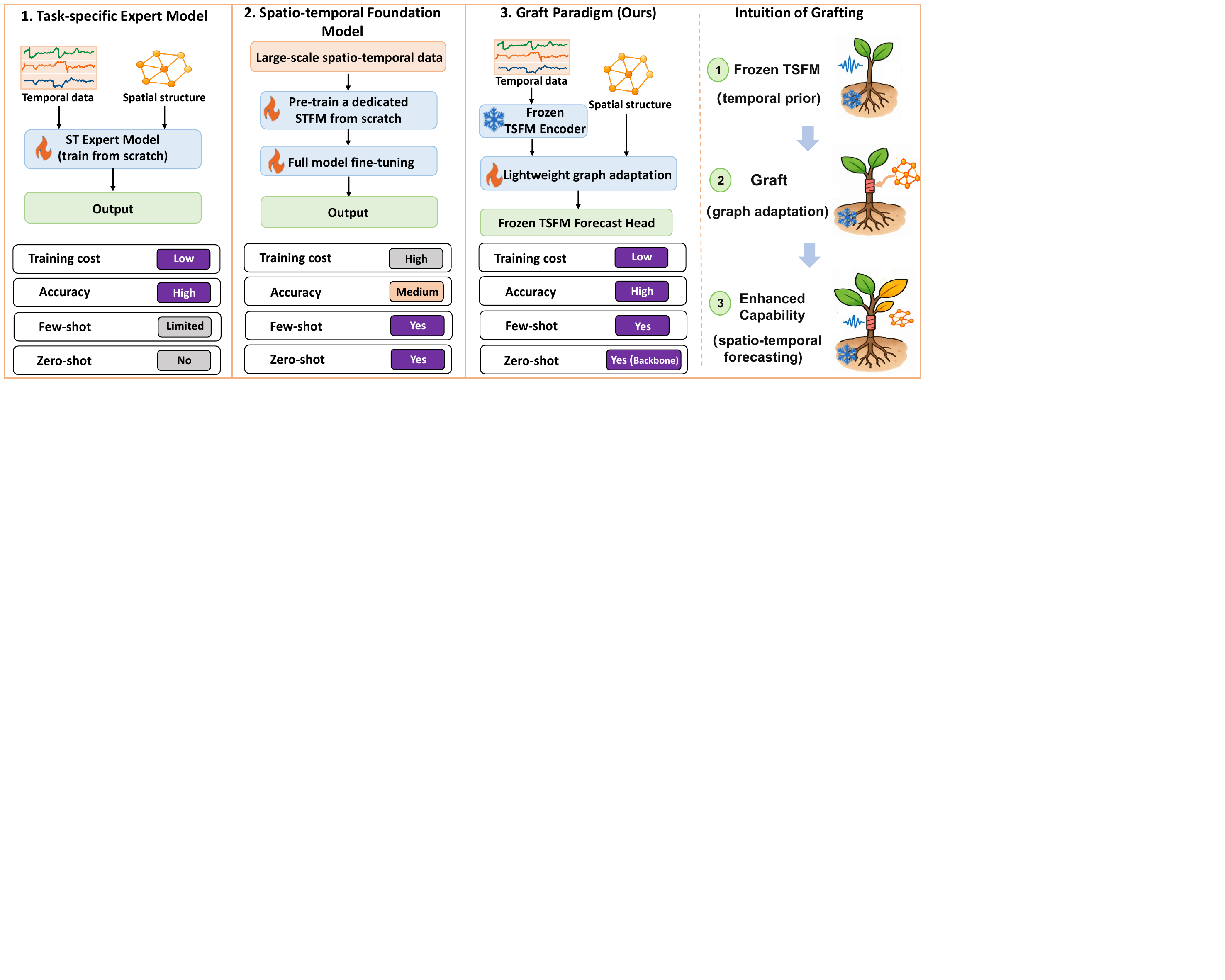}
	\vspace{-8pt}
	\caption{Comparison of existing spatio-temporal forecasting paradigms and the intuition of Graft.}
	\label{fig:compare}
\end{figure}

Despite these advances, pre-training a dedicated spatio-temporal foundation model can require substantial multi-domain data and computational resources, motivating the exploration of more efficient alternatives for downstream adaptation. As shown in Figure \ref{fig:compare}, joint spatio-temporal pre-training usually requires large-scale multi-domain data collection, complex modeling of both temporal dynamics and spatial structures, and substantial computational resources for optimization and deployment. More importantly, spatio-temporal data are intrinsically heterogeneous across domains: while temporal patterns often exhibit recurring dynamics that can transfer across datasets, spatial dependencies are heavily shaped by domain-specific factors such as road topology, sensor layout, functional regions, and local interaction mechanisms. This makes end-to-end spatio-temporal foundation modeling expensive not only in computation, but also in representation design, because a single jointly pre-trained model must simultaneously absorb universal temporal regularities and highly diverse spatial semantics. Moreover, it also risks entangling transferable temporal priors with domain-specific spatial semantics. Such pre-trained spatial knowledge, once baked into the model backbone, may introduce biases when transferred to unseen target domains, thereby interfering with the learning of target spatial structures and potentially limiting downstream spatial adaptation. As a result, the zero-shot forecasting capability of a dedicated spatio-temporal foundation model may not always surpass that of a strong time-series foundation model (TSFM), especially when the latter has learned more generalizable temporal priors from large-scale heterogeneous time-series corpora \cite{b7}. Recent studies on universal spatio-temporal foundation modeling have also highlighted the difficulty of jointly accommodating heterogeneous spatial structures within a single pre-trained model \cite{b8}.

These observations suggest a more practical and principled alternative. Instead of learning a monolithic spatio-temporal foundation model from scratch, one may start from a strong TSFM and adapt it to downstream spatio-temporal forecasting through lightweight graph adaptation. This perspective is based on a natural decomposition of the problem: temporal dynamics often exhibit broadly transferable patterns that can be learned from large-scale heterogeneous time-series corpora, whereas graph-structured dependencies in spatio-temporal systems are strongly shaped by the target domain. From this viewpoint, the frozen TSFM can serve as a reusable temporal backbone, while target-specific spatial relations are introduced through lightweight downstream graph modules. Recent advances in TSFMs such as Chronos, TimesFM, Lag-Llama, and Moirai further support this idea by demonstrating that strong temporal priors can be learned once and transferred across diverse forecasting scenarios \cite{b9}--\cite{b15}. Meanwhile, recent studies on factorized spatio-temporal foundation modeling have shown that separating temporal representation learning from spatial structure adaptation can provide a more scalable way to handle heterogeneous spatial domains \cite{b7}, \cite{b8}. Taken together, these developments suggest that competitive spatio-temporal forecasting does not necessarily require jointly pre-training temporal and spatial knowledge in a dedicated foundation model. Instead, a frozen temporal foundation backbone can be coupled with lightweight target-domain graph adaptation, thereby preserving transferable temporal priors while flexibly incorporating domain-specific spatial dependencies with substantially reduced downstream data and memory requirements.

In this paper, we propose \textbf{Graft}, \textbf{a framework that integrates lightweight graph adaptation into off-the-shelf pre-trained time-series foundation models, extending them to downstream spatio-temporal forecasting.} Graft keeps the TSFM frozen and learns target-domain graph dependencies through lightweight adaptation modules \cite{b16}. Specifically, it extracts latent forecast tokens from the frozen TSFM and constructs temporally aligned relational graph tokens from historical observations, node attributes, and target-domain graph structures. Gated temporal-graph fusion integrates these representations, while a Causal-Mediated Graph Adapter (CMGA) captures direct local, mediated regional, and global contextual effects. The adapted representations are finally decoded by the original frozen forecasting head of the TSFM. Graft provides a plug-and-play and efficient solution for downstream spatio-temporal forecasting. We further evaluate it on multivariate time-series anomaly detection, where spatial topology is replaced by inter-variable dependency graphs, and forecasting is replaced by reconstruction-based detection. This provides a cross-task generalization test across different graph semantics and downstream objectives. The main contributions of this paper are summarized as follows:

\begin{itemize}
	\item We propose Graft, a framework that integrates lightweight target-domain graph adaptation into off-the-shelf pre-trained TSFMs, extending them to downstream spatio-temporal forecasting. Unlike approaches that rely on large-scale spatio-temporal pre-training to build dedicated STFMs or fine-tune the full foundation backbone, Graft keeps the TSFM completely frozen and trains only the lightweight graph adaptation modules.
	\item We develop a temporally aligned graph adaptation mechanism that constructs relational graph tokens from historical observations, node attributes, and target-domain graph structures, and adaptively integrates them with the forecast tokens of frozen TSFMs. This design enables the effective incorporation of multi-scale spatial dependencies while preserving transferable temporal representations.
	\item Experiments show that Graft performs well in few-shot prediction and can effectively adapt while significantly reducing GPU memory usage. Additional anomaly detection experiments validate generalization across different graph semantics and downstream objectives.
\end{itemize}

\section{Related Work}
\subsection{Spatio-temporal Forecasting.}
Task-specific spatio-temporal models combine graph neural networks with recurrent, convolutional, or attention-based temporal modules. Representative methods include DCRNN~\cite{b1}, STGCN~\cite{b22}, Graph WaveNet~\cite{b23}, AGCRN~\cite{b24}, MTGNN~\cite{b25}, PDFormer~\cite{b26}, and STAEformer~\cite{b27}. More recently, Zhu ~\cite{b61} further explore dynamic aggregation of adjacency information within graph convolutional networks for traffic flow prediction, highlighting the importance of adaptive spatial dependency modeling. These models achieve strong in-domain accuracy but are typically trained from scratch for each target dataset, require sufficient labeled data for effective training, and remain closely tied to dataset-specific graph structures.

\subsection{Time-series Foundation Models.}
TSFMs learn transferable temporal priors from large heterogeneous corpora. Chronos~\cite{b9}, TimesFM~\cite{b10}, Lag-Llama~\cite{b11}, Moirai~\cite{b12}, MOMENT~\cite{b13}, Timer~\cite{b14}, and Time-LLM~\cite{b15} demonstrate broad transfer across forecasting and time-series analysis tasks. Complementary to large-scale pre-training, Li ~\cite{b62} propose a preference-guided meta-learning framework (LSTPO) that captures temporal dependency preferences to facilitate few-shot forecasting across different domains. However, most TSFMs do not natively incorporate explicit target-domain graph structures and, when directly applied to spatio-temporal forecasting, often underperform task-specific expert models that explicitly exploit spatial dependencies.

\subsection{Spatio-temporal Foundation Models.}
STEP~\cite{b28}, UniST~\cite{b5}, and OpenCity~\cite{b6} extend large-scale pre-training to spatio-temporal prediction. FactoST~\cite{b7} and FactoST-v2~\cite{b8} further emphasize temporal--spatial factorization to improve transfer across heterogeneous spatial domains. CrossST~\cite{b59} further improves cross-district generalization through dedicated spatio-temporal pre-training and a pattern-bank-based adaptation strategy. Although existing STFMs have demonstrated promising transferability across spatio-temporal domains, they typically require large-scale spatio-temporal pre-training over substantial amounts of data, leading to considerable training and deployment costs. Moreover, because spatial dependencies are highly domain-specific, the transfer of pre-trained spatial priors to unseen target domains can be limited.

\section{Problem Formulation}\label{app:prelim}
\noindent\textbf{Spatio-Temporal Data.}
We formulate spatio-temporal forecasting as modeling the evolution of dynamic signals over a set of spatially related entities. 
Let $\mathcal{D}=\{(\mathbf{X},\mathbf{A},\mathbf{M})\}$ denote a spatio-temporal dataset, where $\mathbf{X}$ represents temporal observations, $\mathbf{A}$ describes graph-structured dependencies among nodes, and $\mathbf{M}$ denotes node attributes.
Specifically, let $\mathcal{V}=\{v_1,\ldots,v_N\}$ be a set of $N$ spatial entities, such as sensors, regions, or stations. 
At each time step $t$, the system state is denoted as
\begin{equation}
	\mathbf{X}_t \in \mathbb{R}^{N \times C},
\end{equation}
where $C$ is the number of observed variables. 
Given a historical window of length $L$, the input sequence is represented as
\begin{equation}
	\mathbf{X}_{t-L+1:t} \in \mathbb{R}^{N \times L \times C}.
\end{equation}
Let $\mathbf{M}\in\mathbb{R}^{N\times C_m}$ denote optional node attributes, where $C_m$ is the attribute dimension.

\noindent\textbf{Graph-Structured Dependencies.}
The graph-structured dependencies among entities are represented by an adjacency matrix
\begin{equation}
	\mathbf{A} \in \mathbb{R}^{N \times N},
\end{equation}
where $\mathbf{A_{ij}>0}$ indicates a directed edge from
node $v_j$ to node $v_i$.
Depending on the application scenario, $\mathbf{A}$ can be derived from physical connectivity, geographical distance, functional similarity, or data-driven correlations.
Since different spatio-temporal domains often involve different node sets, spatial layouts, and interaction mechanisms, graph-structured dependency modeling is usually highly domain-specific.

\noindent\textbf{Spatio-Temporal Forecasting.}
Given historical observations $\mathbf{X}_{t-L+1:t}$ and graph-structured dependency information $\mathbf{A}$, the goal of spatio-temporal forecasting is to predict the future sequence of length $H$:
\begin{equation}
	\mathbf{Y}_{t+1:t+H} \in \mathbb{R}^{N \times H \times C_y},
\end{equation}
where $C_y$ is the number of target variables. 
The forecasting task can be generally formulated as learning a mapping function $f_{\theta}$:
\begin{equation}
	\hat{\mathbf{Y}}_{t+1:t+H}
	=
	f_{\theta}
	\left(
	\mathbf{X}_{t-L+1:t}, \mathbf{A}, \mathbf{M}
	\right),
\end{equation}
where $\hat{\mathbf{Y}}_{t+1:t+H}$ denotes the predicted future sequence.

\noindent\textbf{Pre-trained Time-Series Foundation Models.}
A pre-trained time-series foundation model aims to learn transferable temporal priors from large-scale time-series corpora. 
Given a historical sequence $\mathbf{x}_{t-L+1:t}$, a temporal foundation model parameterized by $\Theta$ can be written as
\begin{equation}
	\hat{\mathbf{y}}_{t+1:t+H}
	=
	\mathcal{F}_{\Theta}
	\left(
	\mathbf{x}_{t-L+1:t}
	\right).
\end{equation}
Although such models provide strong general temporal forecasting ability, they are usually designed for univariate or multivariate time-series forecasting and do not natively incorporate explicit target-domain graph structures. For spatio-temporal forecasting, such graph structures primarily describe spatial dependencies among sensors, regions, or nodes.

\section{Method}\label{app:detailed_method}
\begin{figure*}[ht]
	\centerline{\includegraphics[trim=100 630 100 0, clip,width=\linewidth]{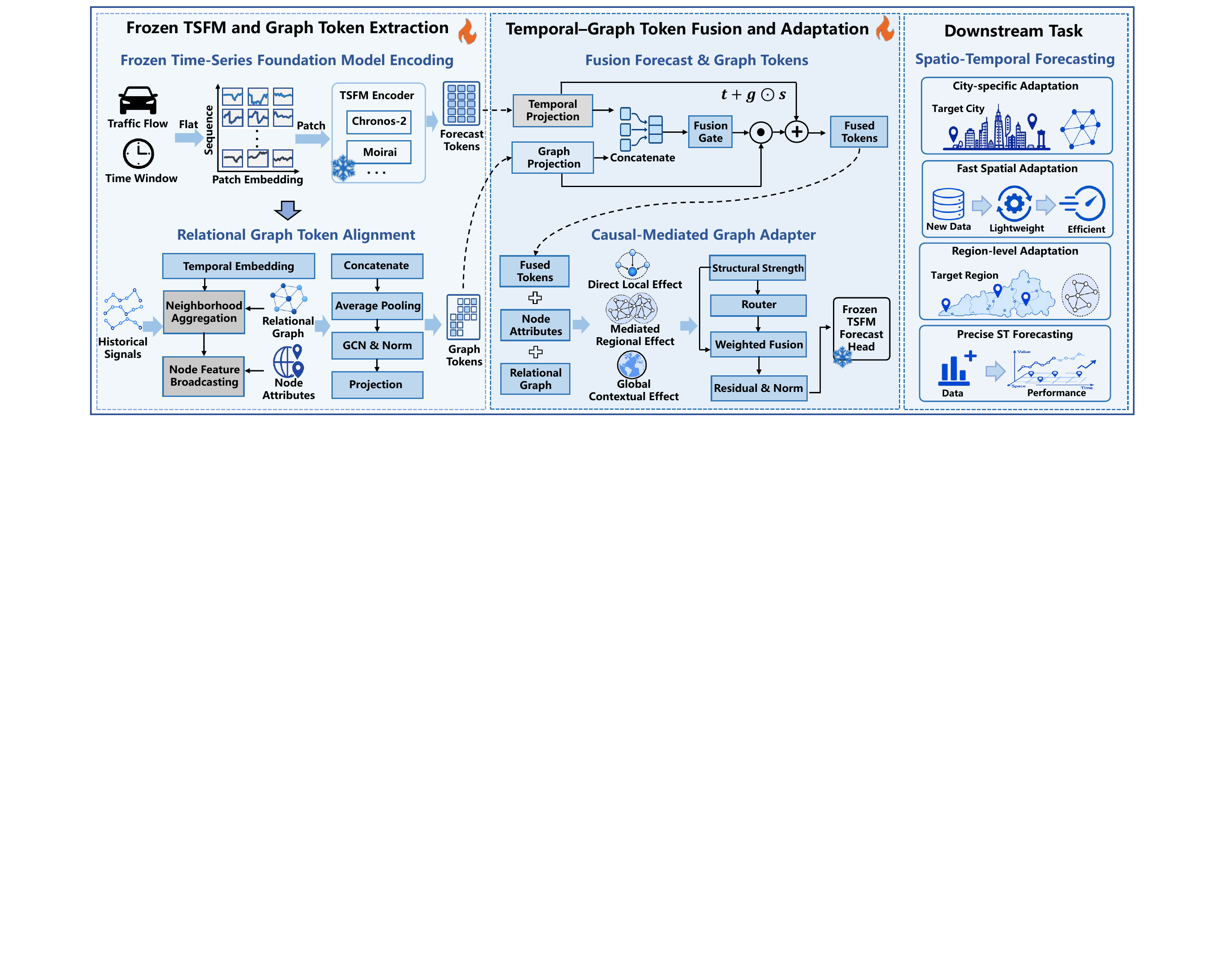}}
	\caption{Overview of Graft. Graft augments frozen TSFM forecast tokens with target-domain relational graph tokens through gated temporal-graph fusion and CMGA. The adapted representations are decoded by the original frozen forecasting head for spatio-temporal forecasting.}
	\label{fig:model}
\end{figure*}

\subsection{Overview}
As shown in Fig.~\ref{fig:model}, the central idea of Graft is to
reuse transferable temporal priors from a pre-trained TSFM
and graft target-specific graph dependencies onto its latent
forecast representations. Let
$\mathcal{F}_{\Theta}=\mathcal{D}_{\Theta}\circ\mathcal{E}_{\Theta}$,
where $\mathcal{E}_{\Theta}$ is the pre-trained encoder and
$\mathcal{D}_{\Theta}$ is its native forecasting head. Both are
frozen throughout adaptation. In our implementation, each graph node
is represented by a univariate sequence, so we write an input batch
as $\mathbf{X}\in\mathbb{R}^{B\times N\times L}$.
For horizon $H$, patch size $S$, and latent dimension $D$, let
$P=\lceil H/S\rceil$ denote the number of output patches. Graft
learns a graph-conditioned adapter $\mathcal{S}_{\phi}$:
\begin{equation}
	\begin{aligned}
		\mathbf{Z}^{T}&=\mathcal{E}_{\Theta}(\mathbf{X})
		\in\mathbb{R}^{B\times N\times P\times D},\\
		\widetilde{\mathbf{Z}}&=\mathcal{S}_{\phi}
		(\mathbf{Z}^{T},\mathbf{X},\mathbf{A},\mathbf{M}),\\
		\widehat{\mathbf{Y}}&=\mathcal{D}_{\Theta}
		(\widetilde{\mathbf{Z}}).
	\end{aligned}
	\label{eq:graft_paradigm}
\end{equation}
Only the adapter parameters $\phi$ are optimized for forecasting.
Crucially, the adapter modifies the forecasting representation
without changing either the TSFM encoder or its original prediction head.

\subsection{Frozen TSFM Forecast Token Extraction}
Given the historical observations $\mathbf{X}\in
\mathbb{R}^{B\times N\times L}$, Graft first
reshapes them into $BN$ node-wise time series:
\begin{equation}
\mathbf{X}^{\mathrm{flat}}
=\mathrm{Reshape}(\mathbf{X})
\in\mathbb{R}^{BN\times L}.
\label{eq:8}
\end{equation}
Each node-wise sequence is processed through the native
forecasting pathway of the frozen TSFM. We extract the
horizon-associated hidden representations immediately
before the original prediction head, without modifying
the backbone's internal architecture or forecasting
mechanism:
\begin{equation}
\mathbf{Z}_{\mathrm{flat}}^{T}
=
\Phi_{\Theta}^{\mathrm{pre}}
(\mathbf{X}^{\mathrm{flat}}; H)
\in\mathbb{R}^{BN\times P\times D}.
\label{eq:9}
\end{equation}
The flattened tokens are then reshaped back to the
node-level form:
\begin{equation}
\mathbf{Z}^{T}
=\mathrm{Reshape}(\mathbf{Z}_{\mathrm{flat}}^{T})
\in\mathbb{R}^{B\times N\times P\times D}.
\label{eq:10}
\end{equation}
These tokens serve as latent forecasting representations
of the frozen TSFM and provide transferable temporal
priors for downstream graph adaptation.

\subsection{Relational Graph Token Alignment}

The frozen TSFM does not explicitly encode the target graph.
We construct relational graph tokens conditioned on observed
history, rather than using a graph embedding independent of
the temporal input. First, we form self-history,
neighbor-history, and node-attribute representations:
\begin{equation}
	\begin{aligned}
		\mathbf{H}^{x}&=\mathrm{MLP}_{x}(\mathbf{X}),\\
		\mathbf{H}^{n}_{:,i,:,:}&=\sum_{j=1}^{N} A_{ij}\mathbf{H}^{x}_{:,j,:,:},\\
		\mathbf{H}^{m}&=\mathrm{MLP}_{m}(\mathbf{M}).
	\end{aligned}
	\label{eq:relational_inputs}
\end{equation}
Here $\mathbf{H}^{x},\mathbf{H}^{n}\in
\mathbb{R}^{B\times N\times L\times d_h}$, whereas
$\mathbf{H}^{m}\in\mathbb{R}^{N\times d_h}$ is broadcast along
batch and time dimensions. Their concatenation is projected and
pooled along the historical time axis:
\begin{equation}
	\mathbf{H}^{0}=\mathrm{MeanPool}_{L}\big(
	\mathrm{MLP}_{c}([\mathbf{H}^{x};\mathbf{H}^{n};\mathbf{H}^{m}])
	\big)\in\mathbb{R}^{B\times N\times d_h}.
	\label{eq:graph_history_pool}
\end{equation}
To propagate structural information, we use two residual GCN
layers \cite{b18}. Let
\begin{equation}
    \widetilde{\mathbf A}=\mathbf A+\mathbf I,
    \quad
    \mathbf D_{\mathrm{in}}
    =\operatorname{diag}(\widetilde{\mathbf A}\mathbf 1),
    \quad
    \mathbf D_{\mathrm{out}}
    =\operatorname{diag}(\widetilde{\mathbf A}^{\top}\mathbf 1),
\end{equation}
\begin{equation}
    \widehat{\mathbf A}
    =
    \mathbf D_{\mathrm{in}}^{-1/2}
    \widetilde{\mathbf A}
    \mathbf D_{\mathrm{out}}^{-1/2}.
\end{equation}
Their shared update is
\begin{equation}
	\mathbf{H}^{\ell}=\mathrm{LN}\!\left(
	\mathbf{H}^{\ell-1}+\mathrm{GELU}\!\left(
	\widehat{\mathbf{A}}\mathbf{H}^{\ell-1}\mathbf{W}_{\ell}
	\right)\right),\quad \ell=1,2.
	\label{eq:relational_gcn}
\end{equation}
After a residual FFN and an output projection, the relational
graph tokens are
\begin{equation}
	\mathbf{Z}^{G}=\mathrm{Expand}_{P}\!\left(
	\mathrm{Proj}\!\left(\mathrm{LN}\!\left(
	\mathbf{H}^{2}+\mathrm{FFN}(\mathbf{H}^{2})
	\right)\right)\right).
	\label{eq:graph_tokens}
\end{equation}
Thus $\mathbf{Z}^{G}\in\mathbb{R}^{B\times N\times P\times D}$
shares the node, patch, and feature dimensions of
$\mathbf{Z}^{T}$. The temporal context enters during graph-token
construction, while expansion aligns the resulting node-level
graph representations with forecast patches.

\subsection{Temporal--Graph Token Fusion}

The relational graph tokens $\mathbf{Z}^{G}$ encode graph-structured dependencies conditioned on the observed temporal context, while the forecast tokens $\mathbf{Z}^{T}$ capture future-oriented temporal priors from the frozen TSFM.
To integrate these complementary representations, we introduce a gated temporal--graph fusion mechanism in the latent forecast-token space.

Given forecast tokens $\mathbf{Z}^{T}$ and relational graph tokens $\mathbf{Z}^{G}$, we first project them into a shared latent space:
\begin{align}
	\mathbf{T}
	=
	\mathrm{MLP}_{T}
	\left(
	\mathbf{Z}^{T}
	\right),
	\mathbf{S}
	=
	\mathrm{MLP}_{S}
	\left(
	\mathbf{Z}^{G}
	\right).
\end{align}
A dimension-wise fusion gate is then computed as
\begin{equation}
	\mathbf{G}
	=
	\sigma
	\left(
	\mathrm{MLP}_{G}
	\left(
	\left[
	\mathbf{T};\mathbf{S}
	\right]
	\right)
	\right),
\end{equation}
where $\sigma(\cdot)$ denotes the sigmoid function.
The fused tokens are obtained by
\begin{equation}
	\mathbf{Z}^{F}
	=
	\mathrm{LN}
	\left(
	\mathbf{T}
	+
	\mathbf{G}\odot \mathbf{S}
	\right),
\end{equation}
where $\odot$ denotes element-wise multiplication.
This design enables the model to adaptively determine how much target-domain graph information should be incorporated into each node, patch, and hidden dimension while preserving the temporal forecasting priors encoded by the frozen TSFM.

\subsection{Causal-Mediated Graph Adapter}
Temporal--graph fusion introduces graph information, but
relational effects can arise at multiple scales. We therefore
use a Causal-Mediated Graph Adapter (CMGA), comprising
direct local, mediated regional, and global contextual paths.
The terminology describes a causal-mediation-inspired
structural inductive bias, not formal causal-effect
identification: $\mathbf{A}$ need not be an identified causal DAG,
and no intervention or counterfactual supervision is used.
We first inject node attributes into the fused tokens:
\begin{equation}
	\mathbf{E}=\mathbf{M}\mathbf{W}_{m},\qquad
	\mathbf{X}^{g}_{:,i,:,:}=\mathbf{Z}^{F}_{:,i,:,:}+\mathbf{E}_{i},
	\label{eq:node_enriched}
\end{equation}
where $\mathbf{X}^{g}\in\mathbb{R}^{B\times N\times P\times D}$
and $\mathbf{W}_m\in\mathbb{R}^{C_m\times D}$.

\noindent\textbf{Direct local effect.}
For observed directed graph edges, we define
$\mathcal E=\{(i,j)\mid A_{ji}>0\}$,
where $(i,j)$ denotes an edge from node $i$ to node $j$. Let
$\mathbf{x}^{g}_{i}=\mathbf{X}^{g}_{:,i,:,:}$.
We construct pairwise edge descriptors and dynamically assign
edge contributions:
\begin{equation}
	\begin{aligned}
		\mathbf{e}_{ij}&=[\mathbf{x}^{g}_{i};\mathbf{x}^{g}_{j};
		\mathbf{x}^{g}_{i}-\mathbf{x}^{g}_{j};
		\mathbf{x}^{g}_{i}\odot\mathbf{x}^{g}_{j}],\\
		\gamma_{ij}&=\sigma(\mathrm{MLP}_{e}(\mathbf{e}_{ij})).
	\end{aligned}
	\label{eq:direct_edge}
\end{equation}
The gated neighbor representation of node $j$ is
\begin{equation}
	\mathbf{N}_{j}=\frac{\displaystyle
		\sum_{i:(i,j)\in\mathcal{E}}\gamma_{ij}\odot\mathbf{x}^{g}_{i}}
	{\displaystyle\sum_{i:(i,j)\in\mathcal{E}}\gamma_{ij}
		+\epsilon},
	\label{eq:gated_neighbors}
\end{equation}
with $\epsilon>0$ for numerical stability. The direct path
combines the self and neighboring tokens through a residual
transformation:
\begin{equation}
	\begin{aligned}
		\mathbf{U}^{d}&=\mathbf{X}^{g}\mathbf{W}^{d}_{s}
		+\mathbf{N}\mathbf{W}^{d}_{n},\\
		\mathbf{V}^{d}&=\mathrm{LN}(\mathbf{X}^{g}
		+\mathrm{GELU}(\mathbf{U}^{d})),\\
		\mathbf{Z}^{d}&=\mathrm{LN}(\mathbf{V}^{d}
		+\mathrm{FFN}_{d}(\mathbf{V}^{d})).
	\end{aligned}
	\label{eq:direct_update}
\end{equation}

\noindent\textbf{Mediated regional effect.}
To represent interactions beyond observed edges, CMGA
learns a soft assignment of nodes to $K$ latent relational
groups. We form
\begin{equation}
	\mathbf{R}=\mathrm{Softmax}(\mathbf{M}\mathbf{W}_{r})
	\in\mathbb{R}^{N\times K},\quad
	\overline{R}_{ik}=\frac{R_{ik}}{\sum_jR_{jk}+\epsilon}.
	\label{eq:region_assignment}
\end{equation}
The column-normalized assignment aggregates node tokens,
and induces a graph over latent groups:
\begin{equation}
	\begin{aligned}
		\mathbf{Q}&=\overline{\mathbf{R}}^{\top}\mathbf{X}^{g}
		\in\mathbb{R}^{B\times K\times P\times D},\\
		\mathbf{A}^{r}&=\overline{\mathbf{R}}^{\top}
		\mathbf{A}\overline{\mathbf{R}},\qquad
		\mathbf{Q}^{n}=\widehat{\mathbf{A}}^{r}\mathbf{Q}.
	\end{aligned}
	\label{eq:regional_graph}
\end{equation}
Here $\widehat{\mathbf{A}}^{r}$ denotes the normalized
latent-group adjacency matrix obtained by applying
Eqs.~(13)--(14) to $\mathbf{A}^{r}$.
We update the mediator tokens and map them back to the
original nodes:
\begin{equation}
	\begin{aligned}
		\mathbf{U}^{m}&=\mathbf{Q}\mathbf{W}^{m}_{s}
		+\mathbf{Q}^{n}\mathbf{W}^{m}_{n},\\
		\mathbf{V}^{m}&=\mathrm{LN}(\mathbf{Q}
		+\mathrm{GELU}(\mathbf{U}^{m})),\\
		\mathbf{Q}^{m}&=\mathrm{LN}(\mathbf{V}^{m}
		+\mathrm{FFN}_{m}(\mathbf{V}^{m})),\\
		\mathbf{Z}^{m}&=\mathbf{R}
		(\mathbf{Q}^{m}\mathbf{W}^{m}_{b}).
	\end{aligned}
	\label{eq:mediated_update}
\end{equation}
This path captures indirect dependencies transmitted through
learned relational groups, even when those groups are not observed.

\noindent\textbf{Global contextual effect.}
The third path summarizes the system-wide state by pooling
node tokens and broadcasting the resulting context:
\begin{equation}
	\begin{aligned}
		\mathbf{G}^{c}&=\frac{1}{N}\sum_{i=1}^{N}\mathbf{x}^{g}_{i},\\
		\mathbf{U}^{g}&=\mathrm{MLP}_{g}([
		\mathbf{X}^{g};\mathrm{Broadcast}(\mathbf{G}^{c})]),\\
		\mathbf{Z}^{g}&=\mathrm{LN}(\mathbf{U}^{g}
		+\mathrm{FFN}_{g}(\mathbf{U}^{g})).
	\end{aligned}
	\label{eq:global_update}
\end{equation}

\noindent\textbf{Dynamic routing and structural modulation.}
Rather than summing all three paths equally, CMGA learns
per-node and per-patch routing weights:
\begin{equation}
	\begin{aligned}
		\boldsymbol{\alpha}&=\mathrm{Softmax}\big(\mathrm{MLP}_{r}
		([\mathbf{X}^{g};\mathbf{Z}^{d};\mathbf{Z}^{m};\mathbf{Z}^{g}])\big),\\
		\mathbf{Z}^{s}&=\alpha_{d}\mathbf{Z}^{d}
		+\alpha_{m}\mathbf{Z}^{m}+\alpha_{g}\mathbf{Z}^{g}.
	\end{aligned}
	\label{eq:dynamic_routing}
\end{equation}
A separate structural-strength gate controls the magnitude
of the graph correction injected into the fused forecast token:
\begin{equation}
	\begin{aligned}
		\mathbf{C}&=\sigma\big(\mathrm{MLP}_{c}(
		[\mathbf{X}^{g};\mathbf{Z}^{d};\mathbf{Z}^{m}])\big),\\
		\widetilde{\mathbf{Z}}&=\mathrm{LN}(
		\mathbf{Z}^{F}+\mathbf{C}\odot\mathbf{Z}^{s}).
	\end{aligned}
	\label{eq:structural_modulation}
\end{equation}
Here $\boldsymbol{\alpha}\in\mathbb{R}^{B\times N\times P\times3}$,
while $\mathbf{C}$ and all three path outputs lie in
$\mathbb{R}^{B\times N\times P\times D}$.
The router selects the relative composition of local,
regional, and global information; the gate separately controls
how strongly that composition corrects the temporal prior.

\subsection{Task-Specific Decoding and Objectives}
\noindent\textbf{Spatio-temporal forecasting.}
The adapted tokens $\widetilde{\mathbf{Z}}$ are reshaped to
$\mathbb{R}^{BN\times P\times D}$ and fed into the
original frozen forecasting head $\mathcal{D}_{\Theta}$,
as in \eqref{eq:graft_paradigm}. No additional forecasting head
is introduced. For probabilistic TSFMs such as Chronos-2,
the decoded quantiles $\widehat{\mathbf{Y}}^{(q)}$ are optimized
using the quantile loss
\begin{equation}
	\begin{aligned}
		\mathcal{L}_{\mathrm{fore}}&=
		\frac{1}{|\mathcal{Q}|}\sum_{q\in\mathcal{Q}}
		\rho_q\!\left(\mathbf{Y}-\widehat{\mathbf{Y}}^{(q)}\right),\\
		\rho_q(u)&=\max(qu,(q-1)u).
	\end{aligned}
	\label{eq:forecast_loss}
\end{equation}
The median quantile $\widehat{\mathbf{Y}}^{(0.5)}$ is used
as the point forecast. For Moirai-small, we instead minimize
MSE on the decoded point predictions. In both cases we train
only $\phi$, keeping $\Theta$ fixed.

\noindent\textbf{Cross-task anomaly detection.}
To test whether the same graph adaptation mechanism extends
beyond physical spatial topology, we regard each variable as
a graph node and replace $\mathbf{A}$ with an inter-variable
dependency graph $\mathbf{A}^{\mathrm{AD}}$.
The same encoder, alignment, fusion, and CMGA yield
$\widetilde{\mathbf{Z}}^{\mathrm{AD}}$, but the forecasting head
is replaced by a lightweight trainable reconstruction
head $\mathcal{D}^{\mathrm{rec}}_{\psi}$:
\begin{equation}
	\begin{aligned}
		\widehat{\mathbf{X}}^{\mathrm{tar}}
		&=\mathcal{D}^{\mathrm{rec}}_{\psi}
		(\widetilde{\mathbf{Z}}^{\mathrm{AD}}),\\
		\mathcal{L}_{\mathrm{rec}}
		&=\frac{\|\mathbf{X}^{\mathrm{tar}}
			-\widehat{\mathbf{X}}^{\mathrm{tar}}\|_F^2}
		{|\mathbf{X}^{\mathrm{tar}}|},\\
		s_t&=\frac{1}{N}\sum_{i=1}^{N}
		(x_{t,i}-\widehat{x}_{t,i})^2.
	\end{aligned}
	\label{eq:anomaly_objective}
\end{equation}
We minimize $\mathcal{L}_{\mathrm{rec}}$ over $\phi$ and $\psi$
while keeping $\Theta$ frozen. This extension changes graph
semantics and prediction objective, but retains the Graft
adaptation mechanism.

\section{Experiments}
\label{sec:experiments}

\subsection{Experimental Setup}
\noindent\textbf{Datasets.}
We evaluate Graft on spatio-temporal forecasting as the primary downstream task and multivariate time-series anomaly detection as a cross-task generalization test. Additionally, we conduct experiments on multivariate time-series forecasting to investigate whether incorporating Graft's adaptation modules affects the original temporal forecasting capability of TSFMs.

\emph{Spatio-temporal forecasting datasets.}
We evaluate the proposed Graft on seven widely used spatio-temporal traffic forecasting benchmarks, including PEMS03, PEMS04, PEMS07, PEMS08, PEMS-BAY, METR-LA, and NYC-BIKE. These datasets cover different traffic scenarios, including traffic flow, traffic speed, and bike trajectory forecasting. The PEMS-series datasets \cite{b29} record traffic flow signals from California highway sensor networks at a 5-minute sampling interval, with the number of regions ranging from 170 to 883. PEMS-BAY and METR-LA \cite{b1} are traffic speed datasets collected from sensor networks with 325 and 207 regions, respectively. NYC-BIKE \cite{b30} contains bike trajectory records with 540 regions and a 30-minute sampling interval. The detailed statistics of these datasets are summarized in Table~\ref{tab:dataset_statistics}.

\emph{Multivariate time-series anomaly detection datasets.}
To further evaluate the cross-task generalization ability of Graft, we conduct additional experiments on four widely used multivariate time-series anomaly detection benchmarks, including SMD \cite{b44}, SWaT \cite{b45}, WADI \cite{b46}, and PSM \cite{b47}. 


\emph{Multivariate time-series forecasting datasets.}
To further investigate whether the incorporation of Graft affects
the original temporal forecasting capability of TSFMs, we conduct
additional experiments on four widely used multivariate time-series
forecasting benchmarks, including ETTh1, ETTm1, ETTm2 \cite{b32}, and Exchange \cite{b60}. 


\noindent\textbf{Data Preprocessing.}
We follow the standard BasicTS \cite{b58} benchmark protocol for chronological data partitioning and preprocessing. Specifically, PEMS03, PEMS04, PEMS07, and PEMS08 are split into training, validation, and test sets with a ratio of 6:2:2, while PEMS-BAY, METR-LA, and NYC-BIKE use a 7:1:2 split. For multivariate time-series forecasting, ETTh1, ETTm1, and ETTm2 are chronologically divided into training, validation, and test sets with a ratio of 6:2:2. The Exchange dataset follows a chronological split of 7:1:2. The input data are standardized using statistics computed exclusively from the training split, and forecasting metrics are calculated after inverse normalization.

\begin{table}[t]
	\centering
	\footnotesize
	\setlength{\tabcolsep}{5pt}
	\renewcommand{\arraystretch}{1.05}
	\caption{Statistics of spatio-temporal traffic benchmark datasets.}
	\label{tab:dataset_statistics}
	
	\begin{tabular}{lcccc}
		\toprule
		\textbf{Dataset} & \textbf{Category} & \textbf{Sample rate} & \textbf{Regions} & \textbf{Time Points} \\
		\midrule
		PEMS03   & Traffic Flow    & 5min  & 358 & 26.2k \\
		PEMS04   & Traffic Flow    & 5min  & 307 & 17.0k \\
		PEMS07   & Traffic Flow    & 5min  & 883 & 28.2k \\
		PEMS08   & Traffic Flow    & 5min  & 170 & 17.9k \\
		\midrule
		PEMS-BAY & Traffic Speed   & 5min  & 325 & 52.1k \\
		METR-LA  & Traffic Speed   & 5min  & 207 & 34.2k \\
		\midrule
		NYC-BIKE & Bike Trajectory & 30min & 540 & 105.2k \\
		\bottomrule
	\end{tabular}
\end{table}





\begin{table}[htbp]
	\centering
	\small
	\setlength{\tabcolsep}{3pt}
	\renewcommand{\arraystretch}{1.12}
	\caption{Frozen time-series foundation models used in Graft.}
	\label{tab:frozen_tsfm_backbones}
	\begin{tabular}{p{0.24\columnwidth} p{0.48\columnwidth} c}
		\toprule
		\textbf{Backbone} 
		& \centering\arraybackslash\textbf{\makecell{Pre-training\\corpus coverage}} 
		& \textbf{Parameters} \\
		\midrule
		Chronos-2 
		& Real-world time-series data and large-scale synthetic data
		& 120M \\
		Moirai-small
		& LOTSA: energy, transport, climate, web, sales, nature, economy, and healthcare
		& 13.8M \\
		\bottomrule
	\end{tabular}
\end{table}

\begin{table*}[t]
	\centering
	\scriptsize
	\setlength{\tabcolsep}{2.5pt}
	\renewcommand{\arraystretch}{0.86}
	\caption{Few-shot forecasting results under short-term and long-term prediction settings. Bold red indicates the best performance, while underlined blue denotes the second-best performance.}
	\label{tab:few_shot_split}
	\resizebox{\textwidth}{!}{
		\begin{tabular}{cccccccccccccccc}
			\toprule
			\multirow{2}{*}{Type} & \multirow{2}{*}{Model}
			& \multicolumn{2}{c}{PEMS03}
			& \multicolumn{2}{c}{PEMS04}
			& \multicolumn{2}{c}{PEMS07}
			& \multicolumn{2}{c}{PEMS08}
			& \multicolumn{2}{c}{PEMS-BAY}
			& \multicolumn{2}{c}{METR-LA}
			& \multicolumn{2}{c}{NYC-BIKE} \\
			\cmidrule(lr){3-4}\cmidrule(lr){5-6}\cmidrule(lr){7-8}\cmidrule(lr){9-10}
			\cmidrule(lr){11-12}\cmidrule(lr){13-14}\cmidrule(lr){15-16}
			& & MAE & RMSE & MAE & RMSE & MAE & RMSE & MAE & RMSE & MAE & RMSE & MAE & RMSE & MAE & RMSE\\
			\midrule
			
			\multicolumn{16}{c}{\textit{Short-term Forecasting} $(12 \rightarrow 12)$} \\
			\midrule
			
			\multirow{5}{*}{TSEMs}
			& Informer  & 23.24 & 37.98 & 29.81 & 45.59 & 37.55 & 62.55 & 31.69 & 51.53 & 2.96 & 6.23 & 4.93 & 9.20 & 2.02 & 7.32\\
			& FEDFormer & 19.66 & 30.15 & 25.22 & 38.46 & 29.41 & 43.96 & 20.49 & 31.84 & 2.58 & 5.37 & 5.31 & 10.55 & 1.96 & 7.13\\
			& DLinear   & 21.94 & 35.30 & 28.37 & 44.57 & 31.89 & 49.65 & 23.10 & 36.35 & 2.21 & 5.20 & 4.57 & 9.82 & 2.87 & 8.64\\
			& PatchTST  & 21.97 & 35.59 & 28.11 & 44.13 & 31.19 & 48.91 & 22.42 & 35.64 & 2.15 & 5.23 & 4.34 & 9.75 & 1.45 & 6.57\\
			& TimeMixer & 21.41 & 33.57 & 27.37 & 42.16 & 30.31 & 46.36 & 22.05 & 34.09 & 2.11 & 4.93 & 4.23 & 9.20 & 1.42 & 6.29\\
			\midrule
			
			\multirow{3}{*}{STEMs}
			& STID       & 22.93 & 34.10 & 26.72 & 40.31 & 31.64 & 46.72 & 23.17 & 34.09 & 2.00 & 4.57 & \secondval{4.00} & \secondval{8.20} & 1.35 & 6.26\\
			& STAEformer & 30.79 & 47.67 & 48.23 & 68.46 & 33.50 & 51.43 & 36.15 & 51.05 & 2.01 & 4.62 & 4.61 & 8.91 & 1.53 & 7.63\\
			& BigST      & 18.41 & 28.45 & 23.97 & 36.88 & 25.72 & 39.72 & 19.40 & 29.96 & 1.91 & \secondval{4.26} & \bestval{3.72} & \bestval{7.19} & 1.07 & \bestval{4.74}\\
			\midrule
			
			\multirow{3}{*}{TSFMs}
			& TimesFM & 21.99 & 35.31 & 27.84 & 43.15 & 32.61 & 50.20 & 22.06 & 33.87 & 2.25 & 5.49 & 5.56 & 12.87 & 2.10 & 7.89\\
			& Moirai   & 21.40 & 32.38 & 33.73 & 54.09 & 35.69 & 51.36 & 38.01 & 53.05 & 2.26 & 5.49 & 4.95 & 12.75 & 2.53 & 8.63\\
			& Rose     & 23.00 & 36.21 & 30.85 & 46.17 & 35.81 & 53.73 & 24.79 & 37.44 & 2.19 & 5.14 & 4.84 & 12.53 & 1.99 & 7.52\\
			\midrule
			
			\multirow{3}{*}{STFMs}
			& UniST    & 40.39 & 53.44 & 42.76 & 59.07 & 40.77 & 54.86 & 35.70 & 46.74 & 5.14 & 8.28 & 8.79 & 14.34 & 2.48 & 8.06\\
			& OpenCity & 17.90 & 28.80 & 24.78 & 40.41 & 44.43 & 65.47 & 32.16 & 48.47 & 2.77 & 6.08 & 4.18 & 8.33 & 2.35 & 7.21\\
			& FactoST-v2 & \secondval{16.75} & 27.20 & \secondval{22.61} & \secondval{35.95} & 24.70 & 40.79 & \secondval{17.65} & 28.44 & \secondval{1.85} & 4.90 & 4.44 & 12.16 & 1.28 & 6.32\\
			\midrule
			
			\multirow{2}{*}{Ours}
			& $\mathrm{Graft}_{\text{Chronos}}$ & \bestval{16.66} & \bestval{26.47} & \bestval{22.49} & \bestval{35.24} & \bestval{23.49} & \secondval{37.57} & 17.81 & \secondval{28.23} & \bestval{1.82} & 4.34 & 5.12 & 12.66 & \secondval{0.96} & 5.28 \\
			& $\mathrm{Graft}_{\text{Moirai}}$ & 16.82 & \secondval{26.61} & 22.86 & 36.13 & \secondval{23.85} & \bestval{37.36} & \bestval{17.44} & \bestval{27.42} & 1.87 & \bestval{4.19} & 5.78 & 12.23 & \bestval{0.95} & \secondval{5.09} \\
			\midrule
			
			\multicolumn{16}{c}{\textit{Long-term Forecasting} $(96 \rightarrow 96)$} \\
			\midrule
			
			\multirow{5}{*}{TSEMs}
			& Informer  & 46.27 & 69.41 & 54.26 & 83.42 & 52.82 & 81.78 & 44.25 & 68.43 & 3.27 & 6.81 & 6.38 & 12.29 & 2.84 & 9.39\\
			& FEDFormer & 71.02 & 113.29 & 93.52 & 124.07 & 74.74 & 108.02 & 108.39 & 143.49 & 4.20 & 7.34 & 9.71 & 16.09 & 2.80 & 9.37\\
			& DLinear   & 76.41 & 113.63 & 85.61 & 125.44 & 106.68 & 147.43 & 76.77 & 109.15 & 4.62 & 9.52 & 7.65 & 13.42 & 3.21 & 10.97\\
			& PatchTST  & 61.22 & 100.33 & 70.71 & 104.00 & 80.09 & 118.54 & 57.31 & 87.33 & 4.32 & 9.22 & 7.20 & 14.17 & 2.07 & 8.36\\
			& TimeMixer & 47.86 & 71.52 & 58.44 & 86.67 & 67.75 & 100.45 & 45.10 & 65.53 & 4.11 & 8.94 & 7.00 & 13.33 & 2.02 & 7.93\\
			\midrule
			
			\multirow{3}{*}{STEMs}
			& STID       & 45.45 & 65.35 & 78.13 & 111.12 & 71.32 & 106.95 & 75.87 & 103.15 & 3.10 & 6.63 & \bestval{5.94} & \secondval{11.91} & 1.71 & 7.19\\
			& STAEformer & 77.42 & 115.67 & 64.12 & 91.95 & 61.45 & 91.06 & 68.45 & 96.14 & 3.28 & 6.65 & \secondval{6.15} & \bestval{11.56} & 2.18 & 8.99\\
			& BigST      & 51.87 & 75.56 & 52.37 & 80.23 & 54.92 & 82.12 & 58.68 & 86.76 & 2.93 & 6.20 & 6.69 & 12.22 & 1.82 & 6.27\\
			\midrule
			
			\multirow{3}{*}{TSFMs}
			& TimesFM & 38.47 & 59.77 & 64.43 & 93.44 & 157.10 & 208.36 & 89.93 & 125.27 & 5.18 & 9.97 & 14.23 & 22.56 & 4.09 & 11.73\\
			& Moirai   & 51.40 & 79.47 & 81.30 & 116.26 & 134.46 & 200.30 & 68.73 & 97.89 & 5.78 & 10.97 & 12.17 & 22.39 & 5.51 & 13.64\\
			& Rose     & 76.67 & 108.90 & 100.22 & 137.06 & 137.43 & 181.66 & 82.34 & 112.47 & 4.55 & 9.18 & 8.49 & 21.24 & 5.46 & 13.05\\
			\midrule
			
			\multirow{3}{*}{STFMs}
			& UniST    & 67.70 & 94.00 & 85.14 & 112.11 & 101.20 & 134.98 & 73.81 & 96.45 & 5.17 & 8.27 & 13.16 & 19.96 & 3.31 & 10.22\\
			& OpenCity & 34.21 & 54.82 & 67.24 & 112.20 & 50.70 & 78.36 & 49.47 & 82.07 & 7.40 & 12.38 & 9.71 & 13.62 & 4.66 & 12.78\\
			& FactoST-v2 & 28.41 & 46.61 & 39.73 & 61.54 & 43.55 & 72.46 & 38.48 & 64.39 & \bestval{2.59} & \secondval{5.99} & 6.39 & 20.81 & 1.44 & 8.72\\
			\midrule
			
			\multirow{2}{*}{Ours}
			& $\mathrm{Graft}_{\text{Chronos}}$ & \bestval{26.85} & \bestval{43.55} & \bestval{35.45} & \bestval{54.37} & \bestval{34.78} & \bestval{58.69} & \bestval{30.94} & \bestval{48.83} & 2.86 & 6.21 & 10.69 & 20.10 & \bestval{0.82} & \bestval{4.32}\\
			& $\mathrm{Graft}_{\text{Moirai}}$ & \secondval{27.87} & \secondval{43.57} & \secondval{35.85} & \secondval{54.82} & \secondval{37.44} & \secondval{58.84} & \secondval{33.20} & \secondval{52.03} & \secondval{2.81} & \bestval{5.94} & 10.86 & 20.62 & \secondval{0.95} & \secondval{5.01}\\
			\bottomrule
		\end{tabular}
	}
\end{table*}

\noindent\textbf{Baselines.}
For spatio-temporal forecasting, we compare Graft with representative baselines from four categories:
\begin{itemize}
	\setlength{\itemsep}{1pt}
	\setlength{\parsep}{0pt}
	\setlength{\topsep}{2pt}
	\item \textbf{Time-Series Expert Models (TSEMs):} Informer \cite{b32}, FEDformer \cite{b33}, DLinear \cite{b34}, PatchTST \cite{b35}, and TimeMixer \cite{b36}.
	\item \textbf{Spatio-Temporal Expert Models (STEMs):} STID \cite{b37}, STAEformer \cite{b27}, and BigST \cite{b38}.
	\item \textbf{Time-Series Foundation Models (TSFMs):} TimesFM \cite{b10}, Moirai \cite{b12}, and Rose \cite{b39}.
	\item \textbf{Spatio-Temporal Foundation Models (STFMs):} UniST \cite{b5}, OpenCity \cite{b6}, and FactoST-v2 \cite{b8}.
\end{itemize}
These baselines cover task-specific forecasting architectures, time-series foundation models, and spatio-temporal foundation models. To ensure a fair comparison with existing methods, we have included some previously published baseline results from FactoST \cite{b7}.

For multivariate time-series anomaly detection, we compare Graft with eleven advanced multivariate time-series anomaly detection methods. The eleven models are: DAGMM \cite{b48}, CAE-M \cite{b49}, OmniAnomaly \cite{b44}, USAD \cite{b50}, GDN \cite{b41}, MSCRED \cite{b52}, TranAD \cite{b53}, MAD-GAN \cite{b54}, TimesNet \cite{b55}, CARLA \cite{b56}, CATCH \cite{b57}.

\noindent\textbf{Implementation Details.}
The experiments were conducted on a Windows 11 platform, and PyTorch 2.5.1+cu124 is used as the deep learning framework. The experimental hardware environment is as follows: CPU: 8 cores; GPU: two NVIDIA RTX A5000 GPUs with 24 GB memory.

We instantiate Graft with two frozen TSFM backbones, Chronos-2 \cite{b31} and Moirai-1.1-R-small (hereafter Moirai-small) \cite{b12}, as summarized in Table~\ref{tab:frozen_tsfm_backbones}. Chronos-2 is a 120M-parameter encoder-only TSFM designed for univariate, multivariate, and covariate-informed forecasting, while Moirai-small is a compact 13.8M-parameter universal forecasting Transformer pre-trained on LOTSA. In the main spatio-temporal forecasting and anomaly
detection experiments, the TSFM backbone parameters are kept frozen. For spatio-temporal forecasting, only the lightweight graph adaptation modules are optimized, while anomaly detection additionally optimizes the reconstruction head.

\begin{table*}[t]
	\centering
	\scriptsize
	\setlength{\tabcolsep}{2.5pt}
	\renewcommand{\arraystretch}{0.7}
	\caption{Zero-shot forecasting results under short-term and long-term settings. Bold red and underlined blue denote the best and second-best results, respectively. Results marked with $^*$ indicate that the corresponding dataset was included in the model pre-training corpus and are excluded from ranking.}
	\label{tab:zero_shot_stfm_comparison}
	\resizebox{\textwidth}{!}{
		\begin{tabular}{ll|cc|cc|cc|cc|cc|cc|cc}
			\toprule
			\multicolumn{2}{c|}{\textbf{Model Type}}
			& \multicolumn{8}{c|}{\textbf{TSFMs}}
			& \multicolumn{6}{c}{\textbf{STFMs}} \\
			\cmidrule(lr){1-2}\cmidrule(lr){3-10} \cmidrule(lr){11-16}
			\multirow{3}{*}{\textbf{Dataset}} & \multirow{3}{*}{\textbf{Horizon}}
			& \multicolumn{2}{c|}{\textbf{\makecell{Graft Backbone \\ (Chronos-2)}}}
			& \multicolumn{2}{c|}{\textbf{Rose}}
			& \multicolumn{2}{c|}{\textbf{TimesFM}}
			& \multicolumn{2}{c|}{\textbf{Moirai}}
			& \multicolumn{2}{c|}{\textbf{FactoST-v2}}
			& \multicolumn{2}{c|}{\textbf{OpenCity}}
			& \multicolumn{2}{c}{\textbf{UniST}} \\
			\cmidrule(lr){3-4} \cmidrule(lr){5-6} \cmidrule(lr){7-8} \cmidrule(lr){9-10}
			\cmidrule(lr){11-12} \cmidrule(lr){13-14} \cmidrule(lr){15-16}
			&
			& MAE & RMSE
			& MAE & RMSE
			& MAE & RMSE
			& MAE & RMSE
			& MAE & RMSE
			& MAE & RMSE
			& MAE & RMSE \\
			\midrule
			
			\multirow{2}{*}{PEMS03}
			& 12$\rightarrow$12
			& \bestval{25.57} & \secondval{41.73}
			& 29.74 & 47.27
			& 29.71 & 49.21
			& 28.23$^*$ & 46.36$^*$
			& \secondval{25.70} & \bestval{40.75}
			& 30.37 & 47.49
			& 101.87 & 129.94 \\
			& 96$\rightarrow$96
			& \secondval{92.80} & \secondval{135.50}
			& 122.93 & 158.76
			& 108.59 & 152.74
			& 74.85$^*$ & 110.78$^*$
			& \bestval{86.90} & \bestval{124.62}
			& 125.18 & 159.23
			& 102.87 & 137.90 \\
			
			\midrule
			\multirow{2}{*}{PEMS04}
			& 12$\rightarrow$12
			& \bestval{32.22} & \bestval{49.69}
			& 38.35 & 57.34
			& 35.00 & 53.27
			& 34.65$^*$ & 52.13$^*$
			& \secondval{33.13} & \secondval{49.92}
			& 39.34$^*$ & 58.50$^*$
			& 67.91 & 87.63 \\
			& 96$\rightarrow$96
			& \secondval{110.24} & 155.11
			& 151.39 & 189.29
			& 127.39 & 171.13
			& 105.95$^*$ & 141.40$^*$
			& \bestval{107.15} & \bestval{147.60}
			& 153.18$^*$ & 188.95$^*$
			& 115.76 & \secondval{153.58} \\
			
			\midrule
			\multirow{2}{*}{PEMS08}
			& 12$\rightarrow$12
			& \bestval{26.88} & \bestval{40.97}
			& 31.70 & 47.77
			& 29.68 & 45.18
			& 38.23$^*$ & 53.12$^*$
			& \secondval{27.11} & \secondval{41.18}
			& 32.45$^*$ & 48.42$^*$
			& 73.46 & 93.14 \\
			& 96$\rightarrow$96
			& 95.66 & 137.88
			& 129.05 & 163.15
			& \secondval{92.72} & \bestval{126.10}
			& 119.10$^*$ & 151.83$^*$
			& \bestval{91.09} & \secondval{127.28}
			& 128.48$^*$ & 161.75$^*$
			& 104.77 & 136.21 \\
			
			\midrule
			\multirow{2}{*}{NYC-BIKE}
			& 12$\rightarrow$12
			& \secondval{1.54} & \secondval{7.72}
			& 2.31 & 8.96
			& \bestval{1.11} & \bestval{7.12}
			& 2.46 & 8.79
			& 2.07 & 8.32
			& 3.30 & 9.37
			& 5.95 & 11.34 \\
			& 96$\rightarrow$96
			& \bestval{1.01} & \bestval{5.52}
			& 2.53 & 9.21
			& \secondval{1.26} & \secondval{6.77}
			& 2.87 & 9.36
			& 1.67 & 7.49
			& 5.41 & 11.32
			& 7.35 & 13.85 \\
            
            \midrule
            \multirow{2}{*}{METR-LA}
            & 12$\rightarrow$12
            & 5.63 & \secondval{13.17}
            & 6.05 & 14.36
            & 6.59 & 14.99
            & \secondval{5.55} & 13.79
            & \bestval{5.32} & \bestval{12.82}
            & 4.30$^*$ & 8.37$^*$
            & 24.33 & 29.31 \\
            & 96$\rightarrow$96
            & \secondval{12.47} & 22.41
            & 12.96 & 23.61
            & 14.16 & 24.01
            & 12.87 & \secondval{22.19}
            & \bestval{10.87} & \bestval{21.49}
            & 10.85$^*$ & 17.60$^*$
            & 25.88 & 30.19 \\
			
			\bottomrule
		\end{tabular}
	}
\end{table*}

\subsection{Few-Shot Spatio-Temporal Forecasting}
\noindent\textbf{Setups.}
We evaluate the proposed Graft under a few-shot setting to examine whether frozen TSFMs can be efficiently adapted to downstream spatio-temporal forecasting tasks with limited supervision. Specifically, only the last 10\% of the labeled training windows are used to optimize the lightweight graph adaptation modules, while the validation
and test splits remain unchanged. Following common evaluation protocols \cite{b37,b40}, we consider both short-term forecasting with $12\rightarrow12$ and long-term forecasting with $96\rightarrow96$, to assess the adaptation ability of different models under different prediction horizons. To verify the generality of the proposed framework, we instantiate Graft with two different frozen temporal foundation backbones, namely Chronos-2 and Moirai-small, denoted as Graft$_{\mathrm{Chronos}}$ and Graft$_{\mathrm{Moirai}}$, respectively. For both variants, the parameters of the TSFM are kept completely frozen during graph adaptation. Our experiments follow the same data partitioning, preprocessing, and few-shot evaluation protocols as the adopted benchmark settings, enabling comparisons under consistent experimental configurations.

\noindent\textbf{Results.}
The few-shot results in Table~\ref{tab:few_shot_split} demonstrate that Graft can effectively enhance the downstream spatio-temporal forecasting capability of pre-trained TSFMs. Compared with dedicated spatio-temporal foundation models, Graft provides a more cost-effective adaptation paradigm. Graft keeps the temporal foundation backbone completely frozen and only optimizes lightweight graph adaptation modules on the target data. Despite this substantially lower cost, Graft achieves stronger or more competitive forecasting accuracy than existing STFMs on most benchmarks. This indicates that reusing a general time-series foundation model and learning a compact spatial adapter can be a more efficient and effective alternative to building a dedicated spatio-temporal foundation model from scratch.

The results also validate the generality of the proposed framework. Graft achieves consistent improvements when instantiated with different frozen TSFM backbones, including Chronos-2 and Moirai-small. This suggests that Graft is not tied to a specific temporal foundation model architecture and can integrate lightweight graph adaptation into diverse frozen TSFMs for downstream spatio-temporal forecasting tasks.

\subsection{Zero-shot Prediction}
\noindent\textbf{Setups.}
We further conduct zero-shot prediction experiments to examine the inherent spatio-temporal forecasting capability of different foundation models without any downstream adaptation. Following the same data split and evaluation protocol as the few-shot setting, we evaluate all models on both short-term forecasting ($12\rightarrow12$) and long-term forecasting ($96\rightarrow96$). For the proposed framework, we report the zero-shot performance of the frozen TSFM backbone used in Graft, denoted as Graft Backbone. No task-specific parameter is trained in this setting. The evaluation therefore reflects the raw forecasting capability of the pre-trained temporal backbone before graph adaptation. Results marked with $^*$ indicate that the corresponding dataset was included in the model pre-training corpus and are excluded from ranking. To avoid potential temporal overlap between pre-training and evaluation data, we conservatively exclude PEMS-BAY and PEMS07 from the cross-model zero-shot evaluation. Specifically, Chronos-2 lists "LargeST (2017) with 8,196 time series" in its pre-training corpus \cite{b31}. This entry matches the 2017-specific LargeST subset. Since both PEMS-BAY and PEMS07 were collected during 2017, they are excluded to ensure a more reliable zero-shot evaluation.

\begin{table*}[t]
	\centering
	\caption{Anomaly detection performance comparison on SMD, SWaT, WADI, and PSM.}
	\label{tab:anomaly_detection}
	\setlength{\tabcolsep}{5.5pt}
	\renewcommand{\arraystretch}{1.05}
	\begin{tabular}{l|ccc|ccc|ccc|ccc}
		\toprule
		\textbf{Dataset}
		& \multicolumn{3}{c|}{\textbf{SMD}}
		& \multicolumn{3}{c|}{\textbf{SWaT}}
		& \multicolumn{3}{c|}{\textbf{WADI}}
		& \multicolumn{3}{c}{\textbf{PSM}} \\
		
		\textbf{Metric}
		& $\mathrm{F1_T}$ & $\mathrm{F1}$ & $\mathrm{F1_{PA}}$
		& $\mathrm{F1_T}$ & $\mathrm{F1}$ & $\mathrm{F1_{PA}}$
		& $\mathrm{F1_T}$ & $\mathrm{F1}$ & $\mathrm{F1_{PA}}$
		& $\mathrm{F1_T}$ & $\mathrm{F1}$ & $\mathrm{F1_{PA}}$ \\
		\midrule
		
		DAGMM
		& 0.379 & 0.435 & 0.840
		& 0.370 & 0.770 & 0.841
		& 0.406 & 0.279 & 0.363
		& 0.458 & 0.478 & 0.899 \\
		
		CAE-M
		& 0.332 & 0.397 & 0.833
		& 0.288 & 0.723 & 0.812
		& 0.238 & 0.138 & 0.208
		& 0.444 & 0.447 & 0.823 \\
		
		USAD
		& 0.364 & 0.426 & 0.841
		& 0.386 & 0.770 & 0.824
		& 0.406 & 0.279 & 0.375
		& 0.451 & 0.432 & 0.841 \\
		
		OmniAnomaly
		& 0.353 & 0.415 & 0.804
		& 0.376 & 0.775 & 0.838
		& 0.410 & 0.281 & 0.387
		& 0.463 & 0.489 & 0.831 \\
		
		GDN
		& \secondval{0.527} & 0.506 & 0.929
		& 0.384 & \secondval{0.784} & 0.846
		& 0.412 & 0.312 & 0.662
		& 0.441 & 0.444 & 0.910 \\
		
		MSCRED
		& 0.329 & 0.401 & 0.832
		& 0.277 & 0.723 & 0.812
		& 0.311 & 0.221 & 0.261
		& 0.440 & 0.470 & 0.770 \\
		
		TranAD
		& 0.390 & 0.457 & 0.827
		& 0.376 & 0.782 & 0.846
		& 0.353 & 0.328 & 0.671
		& \secondval{0.516} & \bestval{0.545} & 0.863 \\
		
		MAD-GAN
		& 0.352 & 0.419 & 0.839
		& 0.370 & 0.773 & 0.833
		& 0.353 & 0.259 & 0.275
		& 0.475 & 0.486 & 0.895 \\
		
		TimesNet
		& 0.374 & 0.442 & 0.851
		& 0.387 & 0.774 & 0.807
		& 0.382 & 0.291 & 0.448
		& 0.452 & 0.441 & 0.846 \\
		
		CARLA
		& 0.523 & 0.511 & 0.904
		& \secondval{0.403} & 0.779 & 0.816
		& 0.412 & 0.337 & 0.575
		& 0.489 & \secondval{0.524} & 0.874 \\
		
		CATCH
		& 0.517 & \secondval{0.529} & \secondval{0.931}
		& 0.396 & 0.781 & \secondval{0.850}
		& \secondval{0.419} & \secondval{0.351} & \secondval{0.675}
		& 0.501 & 0.473 & \secondval{0.914} \\
		
		\midrule
		
		Graft (Ours)
		& \bestval{0.585} & \bestval{0.554} & \bestval{0.935}
		& \bestval{0.551} & \bestval{0.799} & \bestval{0.862}
		& \bestval{0.521} & \bestval{0.466} & \bestval{0.766}
		& \bestval{0.571} & 0.516 & \bestval{0.952} \\
		
		\bottomrule
	\end{tabular}
\end{table*}

\begin{figure*}[t]
	\centering
	\subfigure[WADI]{
		\includegraphics[trim=0 0 0 0, clip, width=0.31\linewidth]{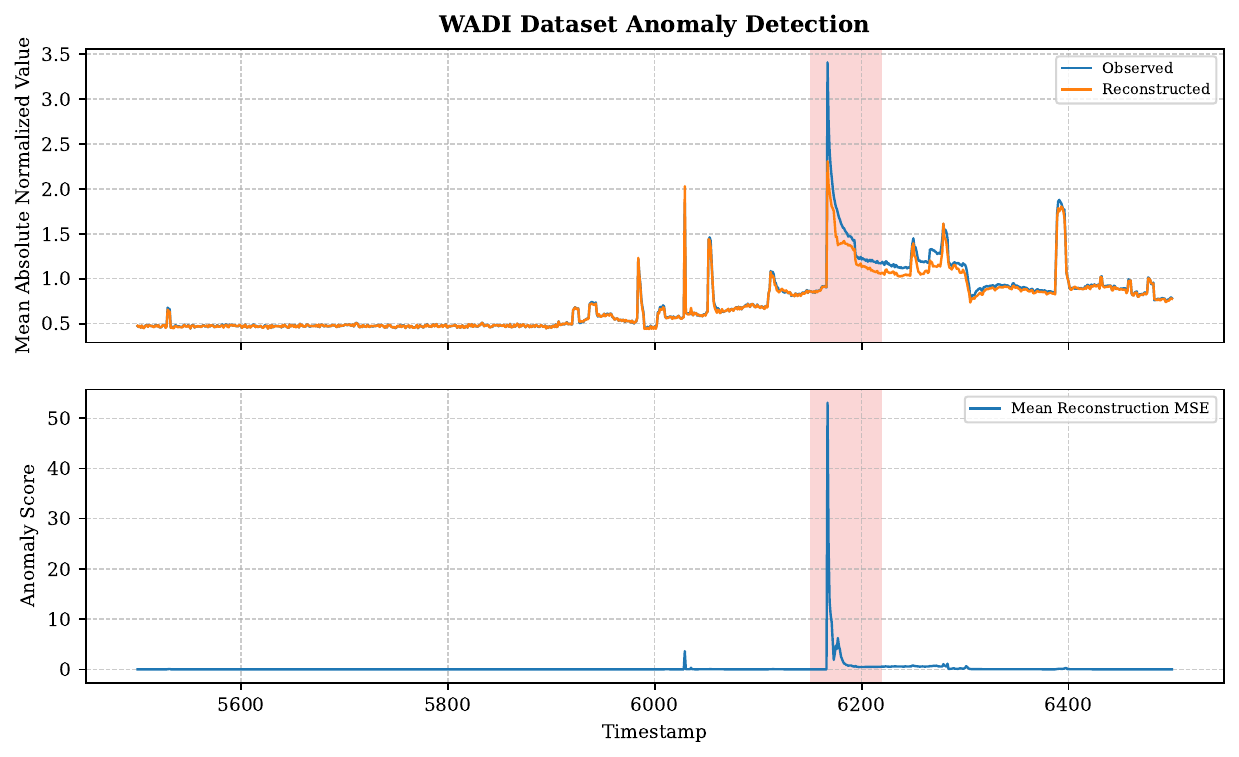}
	}
	\hfill
	\subfigure[PSM]{
		\includegraphics[trim=0 0 0 0, clip, width=0.31\linewidth]{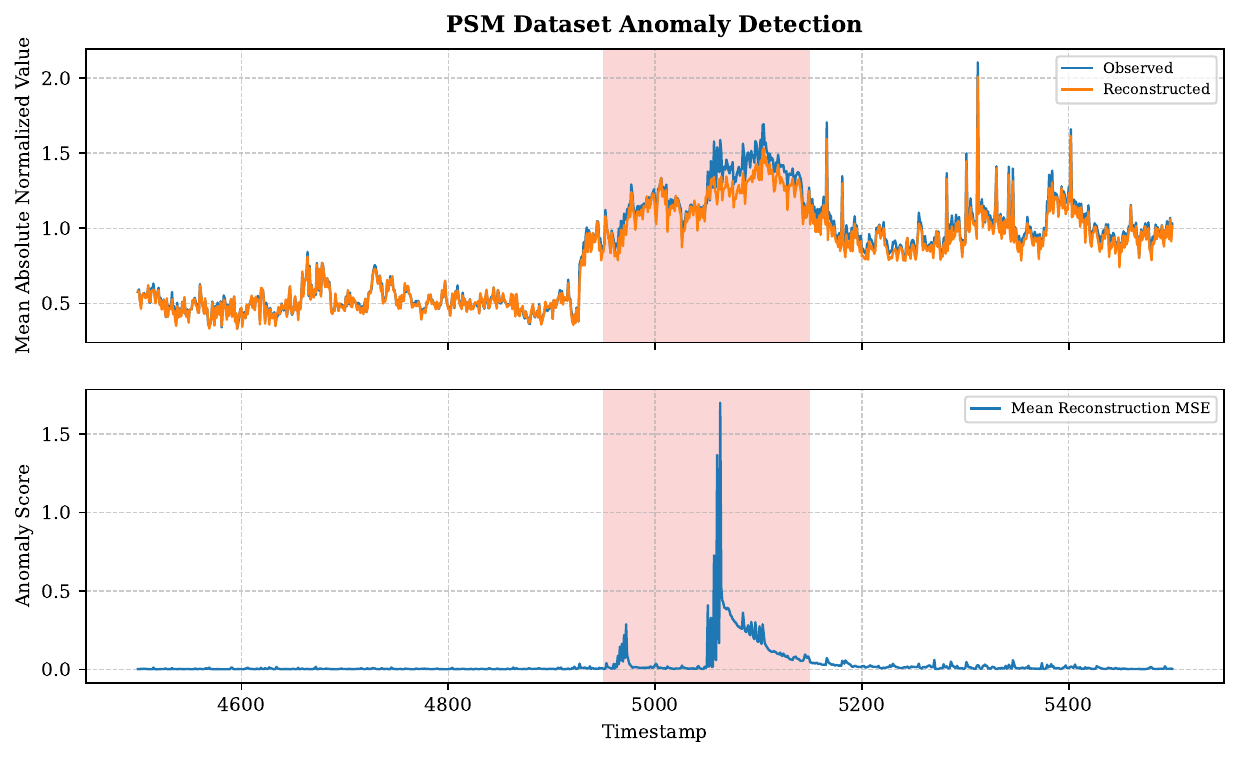}
	}
	\hfill
	\subfigure[SWaT]{
		\includegraphics[trim=0 0 0 0, clip, width=0.31\linewidth]{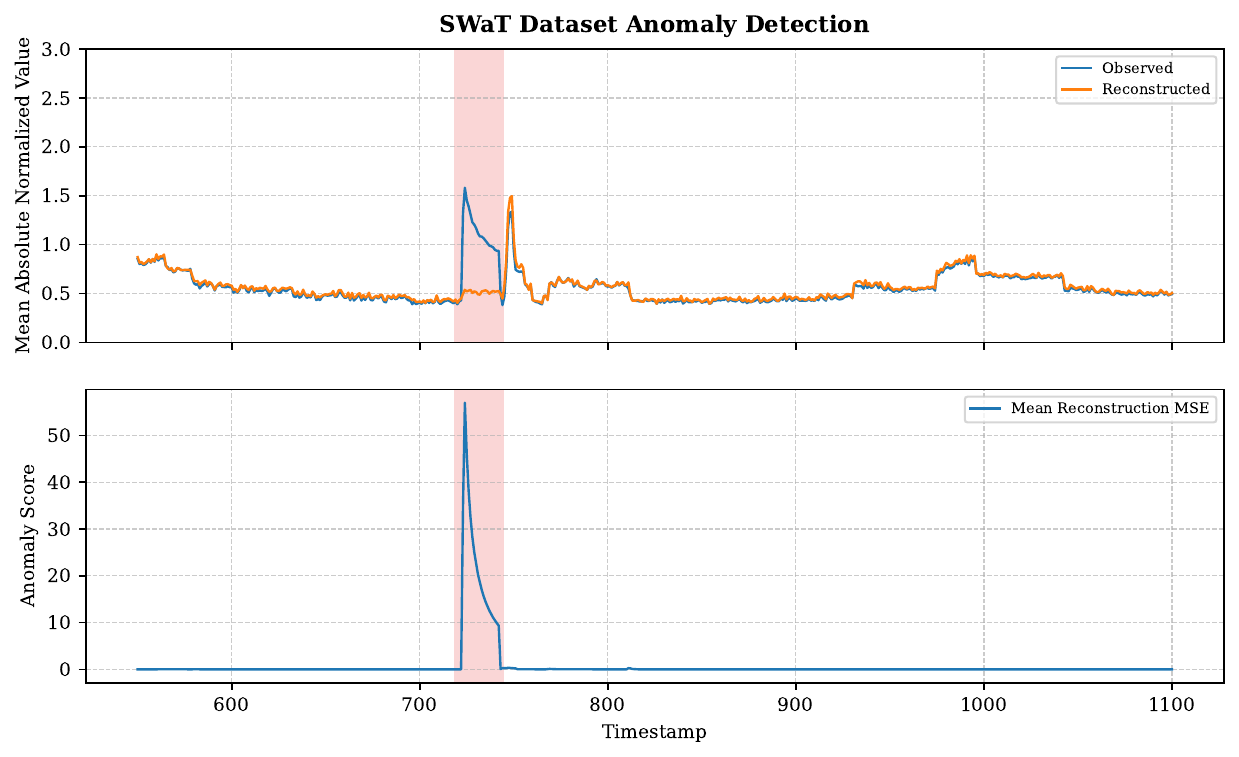}
	}
	\caption{Visualization of anomaly detection results on WADI, PSM, and SWaT. The upper panels compare the mean absolute normalized observations and reconstructions across variables, while the lower panels show the corresponding mean reconstruction MSE.}
	\label{fig:anomaly_visualization}
\end{figure*}

\noindent\textbf{Results.}
The zero-shot results are shown in Table~\ref{tab:zero_shot_stfm_comparison}. The zero-shot comparison shows that dedicated spatio-temporal pre-training does not consistently outperform the evaluated general-purpose TSFMs across all benchmark settings. The frozen Chronos-2 backbone is competitive with existing STFMs despite not using target-domain graph structure during pre-training. The contrast is particularly informative because temporal regularities such as trend, seasonality, and local continuity can transfer across datasets, whereas graph topology and spatial interactions are strongly domain dependent. This observation motivates the design choice of Graft: rather than binding temporal and spatial knowledge inside a jointly pre-trained backbone, it preserves the transferable temporal prior and introduces graph structure only when adapting to the target domain.

\subsection{Cross-Task Anomaly Detection}
\noindent\textbf{Setups.}
To evaluate the generalization ability of the proposed graph adaptation mechanism beyond spatio-temporal forecasting, we further conduct experiments on four widely used multivariate time-series anomaly detection benchmarks, including SMD, SWaT, WADI, and PSM. We use Chronos-2 as the frozen temporal foundation backbone. In contrast to spatio-temporal forecasting, where graph structures describe spatial dependencies among sensors or regions, each variable is treated as a graph node in anomaly detection, and the physical spatial topology is replaced by an inter-variable dependency graph.
Following graph-based multivariate time-series anomaly detection methods \cite{b41,b42,b43}, we construct an inter-variable dependency graph using only normal training data.
Specifically, instantaneous dependencies are estimated using absolute Pearson correlations, while lag-aware dependencies are measured using the maximum absolute cross-correlation within three temporal lags.
The two dependency components are equally weighted, and the top-5 dependencies of each variable are retained to obtain a sparse relational graph.
Following existing anomaly detection studies, we report $\mathrm{F1_T}$, F1, and $\mathrm{F1_{PA}}$ as the evaluation metrics. F1 denotes the standard point-wise F1 score. $\mathrm{F1_T}$ is the range-based F1 score that considers anomaly intervals. $\mathrm{F1_{PA}}$ represents the point-adjusted F1 score, where a predicted anomaly point within a ground-truth anomaly range indicates that the entire range is successfully detected.

\textbf{Results.}
Table~\ref{tab:anomaly_detection} reports the anomaly detection results on four multivariate time-series benchmarks.
In particular, Graft consistently improves all three metrics on SMD, SWaT, and WADI, and achieves the best $\mathrm{F1_T}$ and $\mathrm{F1_{PA}}$ on PSM.
The gains are especially pronounced on SWaT and WADI, indicating the effectiveness of Graft in modeling abnormal behaviors under inter-variable dependency structures.
By replacing spatial graphs with inter-variable dependency graphs and forecasting with reconstruction-based detection, the same graph adaptation mechanism can be transferred to a different temporal-graph task without modifying the frozen TSFM backbone. These results suggest that the proposed graph adaptation design is applicable beyond physical spatial topology.
Figure~\ref{fig:anomaly_visualization} further visualizes the reconstruction behavior on representative anomaly intervals. The reconstructed signals closely follow the observed patterns during normal periods, while larger reconstruction deviations and increased anomaly scores appear around anomalous intervals. These results qualitatively support the effectiveness of Graft for anomaly detection under inter-variable graph structures.

\subsection{Model Analysis}
\noindent\textbf{Adaptation Analysis.}
Table~\ref{tab:zero_few_shot_improvement} summarizes the performance change from raw zero-shot backbone inference to few-shot Graft adaptation. The results show that training only the graph adaptation framework can bring substantial improvements to downstream spatio-temporal forecasting. Graft consistently reduces both MAE and RMSE across different datasets and forecasting horizons. These results show that lightweight graph adaptation can substantially improve the forecasting performance of frozen TSFMs, particularly under longer prediction horizons. Since the TSFM backbone remains frozen, the performance gains mainly come from learning target-domain features rather than updating temporal foundation model parameters.

\begin{figure}[h]
	\centering
	\subfigure[PEMS04]{
		\includegraphics[trim=0 0 0 0, clip, width=0.46\linewidth]{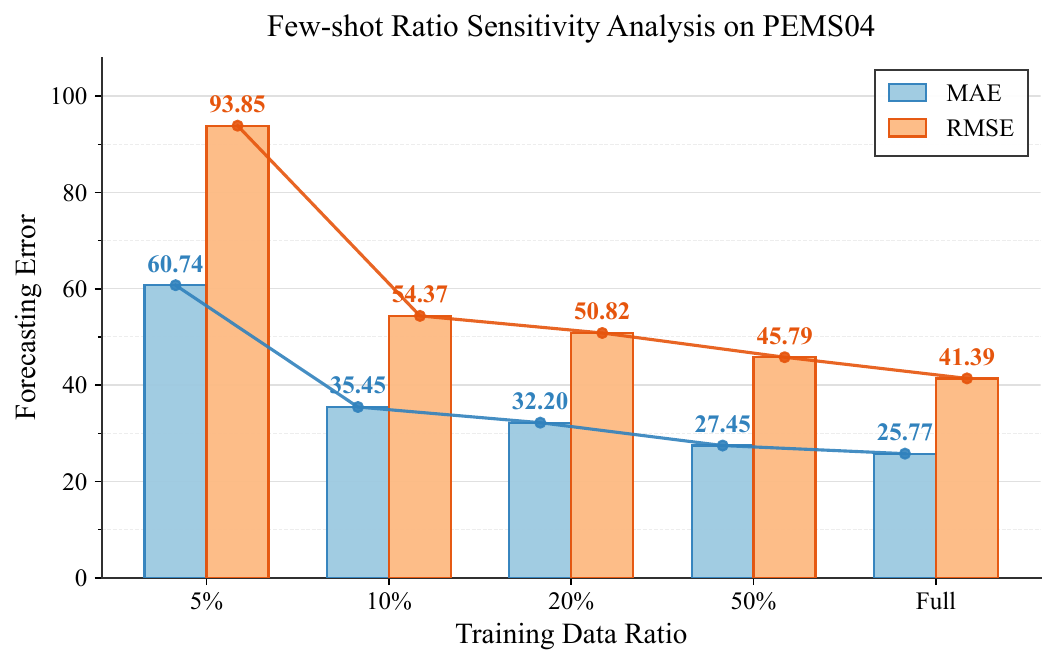}
	}
	\subfigure[PEMS08]{
		\includegraphics[trim=0 0 0 0, clip, width=0.46\linewidth]{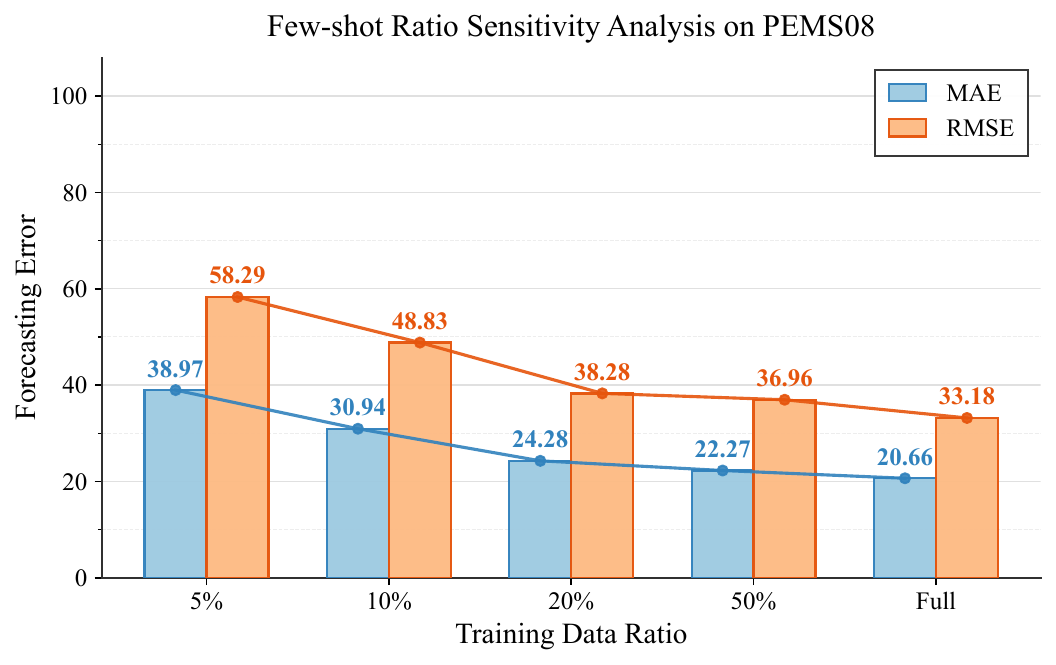}
	}\\
	\caption{Few-shot ratio sensitivity analysis on PEMS04 and PEMS08 under the 96-to-96 forecasting setting.}
	\label{fig:fewshot_ratio_sensitivity}
\end{figure}

\begin{table}[t]
	\centering
	\scriptsize
	\setlength{\tabcolsep}{2.5pt}
	\renewcommand{\arraystretch}{0.85}
	\caption{Relative improvement from the zero-shot Graft backbone to few-shot Graft, where the few-shot setting uses only 10\% labeled training data to train the graph adaptation framework while keeping the backbone frozen.}
	\label{tab:zero_few_shot_improvement}
	\resizebox{\columnwidth}{!}{
		\begin{tabular}{ll|cc|cc|cc}
			\toprule
			\multirow{2}{*}{\textbf{Dataset}} 
			& \multirow{2}{*}{\textbf{Horizon}}
			& \multicolumn{2}{c|}{\makecell{\textbf{Zero-shot}\\\textbf{Backbone}}}
			& \multicolumn{2}{c|}{\makecell{\textbf{Few-shot}\\\textbf{Graft}}}
			& \multicolumn{2}{c}{\textbf{Improvement}} \\
			\cmidrule(lr){3-4} \cmidrule(lr){5-6} \cmidrule(lr){7-8}
			& 
			& MAE & RMSE
			& MAE & RMSE
			& MAE & RMSE \\
			\midrule
			\multirow{2}{*}{PEMS03}
			& 12$\rightarrow$12
			& 25.57 & 41.73
			& 16.66 & 26.47
			& 34.85\% & 36.57\% \\
			& 96$\rightarrow$96
			& 92.80 & 135.50
			& 26.85 & 43.55
			& 71.07\% & 67.86\% \\
			\midrule
			\multirow{2}{*}{PEMS04}
			& 12$\rightarrow$12
			& 32.22 & 49.69
			& 22.49 & 35.24
			& 30.20\% & 29.08\% \\
			& 96$\rightarrow$96
			& 110.24 & 155.11
			& 35.45 & 54.37
			& 67.84\% & 64.95\% \\
			\midrule
			\multirow{2}{*}{PEMS-BAY}
			& 12$\rightarrow$12
			& 2.14 & 5.37
			& 1.82 & 4.34
			& 14.95\% & 19.18\% \\
			& 96$\rightarrow$96
			& 5.01 & 10.12
			& 2.86 & 6.21
			& 42.91\% & 38.64\% \\
			\midrule
			\multirow{2}{*}{PEMS07}
			& 12$\rightarrow$12
			& 36.97 & 57.46
			& 23.49 & 37.57
			& 36.46\% & 34.62\% \\
			& 96$\rightarrow$96
			& 128.73 & 179.60
			& 34.78 & 58.69
			& 72.98\% & 67.32\% \\
			\midrule
			\multirow{2}{*}{PEMS08}
			& 12$\rightarrow$12
			& 26.88 & 40.97
			& 17.81 & 28.23
			& 33.74\% & 31.10\% \\
			& 96$\rightarrow$96
			& 95.66 & 137.88
			& 30.94 & 48.83
			& 67.66\% & 64.59\% \\
			\midrule
			\multirow{2}{*}{METR-LA}
			& 12$\rightarrow$12
			& 5.63 & 13.17
			& 5.12 & 12.66
			& 9.06\% & 3.87\% \\
			& 96$\rightarrow$96
			& 12.47 & 22.41
			& 10.69 & 20.10
			& 14.27\% & 10.31\% \\
			\midrule
			\multirow{2}{*}{NYC-BIKE}
			& 12$\rightarrow$12
			& 1.54 & 7.72
			& 0.96 & 5.28
			& 37.66\% & 31.61\% \\
			& 96$\rightarrow$96
			& 1.01 & 5.52
			& 0.82 & 4.32
			& 18.81\% & 21.74\% \\
			\bottomrule
		\end{tabular}
	}
\end{table}

\noindent\textbf{Cross-Task Graph Adaptation Analysis.}
To further examine whether the performance gains on anomaly detection originate from graph adaptation rather than the frozen temporal backbone alone, we compare Graft with a temporal-only baseline that directly attaches a reconstruction head to the frozen TSFM. As shown in Table~\ref{tab:graph_adaptation_ad}, Graft consistently improves all evaluation metrics on both WADI and PSM. These consistent gains show that modeling inter-variable dependencies through the constructed relational graph substantially improves detection of temporally correlated abnormal behaviors, further supporting Graft's effectiveness when transferred to a different downstream task and graph semantics.

\noindent\textbf{Preservation of General Temporal Forecasting Capability.}
To investigate whether incorporating Graft's adaptation modules compromises Chronos-2's original temporal forecasting capability, we run additional experiments on four widely used multivariate time-series forecasting benchmarks: ETTh1, ETTm1, ETTm2, and Exchange. We compare two configurations: (1) Chronos-2 Full FT, which fine-tunes all parameters of the pre-trained Chronos-2 model, and (2) Graft Full FT, which jointly fine-tunes the entire Chronos-2 backbone and all Graft adaptation modules in an end-to-end manner.

Both configurations use the same pre-trained Chronos-2 initialization, chronological data partitions, few-shot training subset, and forecasting protocol. Since these pure time-series data do not have a clear physical spatial topology, we construct a self-loop-only adjacency matrix $\mathbf{A}=\mathbf{I}_N$ and use zero node descriptors. Furthermore, Graft's graph adaptation modules operate independently on each variable through isolated single-node graphs, preventing additional cross-variable message passing. This setting allows us to examine whether the additional Graft transformations interfere with the temporal forecasting capability of the original foundation model without introducing artificial spatial dependencies.

Table~\ref{tab:temporal_capability} reports the forecasting results. These results indicate that introducing Graft's additional adaptation modules does not systematically degrade the temporal forecasting performance of Chronos-2, even in the absence of explicit spatial topology.

\begin{figure}[htbp]
	\centerline{\includegraphics[trim=0 0 0 0, clip,width=1\linewidth]{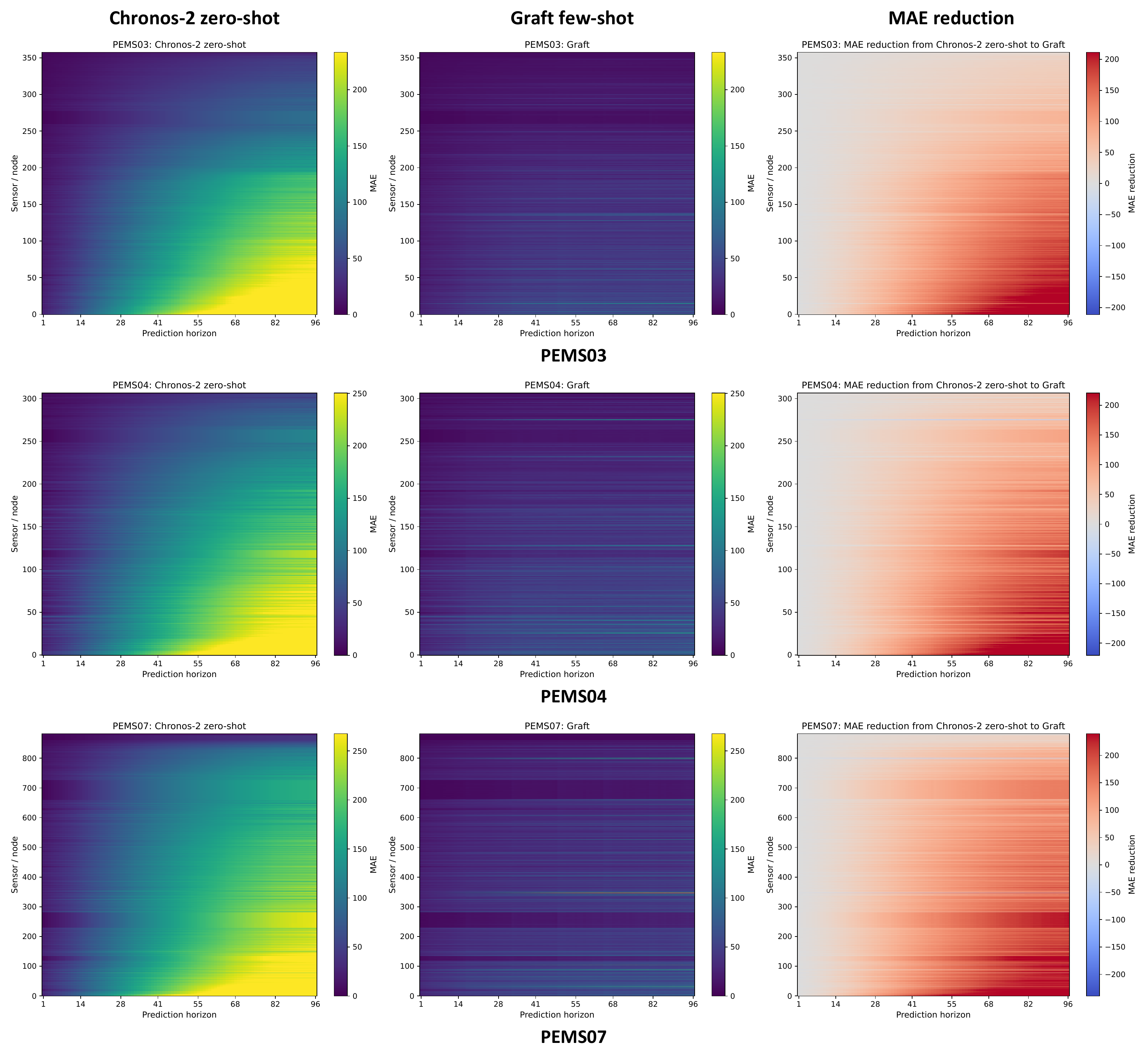}}
	\caption{Node-wise spatial error visualization under the 10\% few-shot setting. Each row corresponds to one dataset, and the three columns show the node-horizon MAE heatmaps of Chronos-2 zero-shot forecasting, Graft few-shot forecasting, and the MAE reduction from Chronos-2 zero-shot to Graft, respectively. The horizontal axis denotes the prediction horizon, and the vertical axis denotes traffic sensors sorted by the average zero-shot error.}
	\label{fig:spatial_error_heatmap}
\end{figure}

\begin{table}[t]
	\centering
	\caption{Effectiveness of graph adaptation for cross-task anomaly detection on WADI and PSM.}
	\label{tab:graph_adaptation_ad}
	\setlength{\tabcolsep}{4pt}
	\renewcommand{\arraystretch}{1.15}
	\footnotesize
	\begin{tabular}{l|ccc|ccc}
		\toprule
		\multirow{2}{*}{\textbf{Method}}
		& \multicolumn{3}{c|}{\textbf{WADI}}
		& \multicolumn{3}{c}{\textbf{PSM}} \\
		& $\mathrm{F1_T}$ & $\mathrm{F1}$ & $\mathrm{F1_{PA}}$
		& $\mathrm{F1_T}$ & $\mathrm{F1}$ & $\mathrm{F1_{PA}}$ \\
		\midrule
		\makecell[l]{Frozen TSFM\\+ Recon. Head}
		& 0.480 & 0.423 & 0.727
		& 0.481 & 0.468 & 0.916 \\
		
		Graft
		& \textbf{0.521} & \textbf{0.466} & \textbf{0.766}
		& \textbf{0.571} & \textbf{0.516} & \textbf{0.952} \\
		\bottomrule
	\end{tabular}
\end{table}

\begin{table}[t]
    \centering
    \caption{Few-shot forecasting results under full fine-tuning
on four multivariate time-series benchmarks
with the $96\rightarrow96$ setting.}
    \label{tab:temporal_capability}

    \setlength{\tabcolsep}{5pt}
    \renewcommand{\arraystretch}{1.08}

    \begin{tabular}{lcc|cc}
        \toprule
        \multirow{2}{*}{Dataset}
        & \multicolumn{2}{c|}{Chronos-2 Full FT}
        & \multicolumn{2}{c}{Graft-augmented Full FT} \\
        \cmidrule(lr){2-3}
        \cmidrule(lr){4-5}
        & MAE & RMSE & MAE & RMSE \\
        \midrule
        ETTh1
        & \textbf{1.88} & 3.51
        & 1.89 & \textbf{3.50} \\

        ETTm1
        & \textbf{1.61} & 3.06
        & 1.63 & \textbf{3.03} \\

        ETTm2
        & 2.15 & 3.55
        & \textbf{2.09} & \textbf{3.45} \\

        Exchange
        & 0.0196 & 0.0318
        & \textbf{0.0195} & \textbf{0.0316} \\
        \bottomrule
    \end{tabular}
\end{table}

\noindent\textbf{Few-shot Ratio Sensitivity Analysis.}
To further investigate the data efficiency of Graft, we evaluate its performance under different training data ratios on PEMS04 and PEMS08, as shown in Fig.~\ref{fig:fewshot_ratio_sensitivity}. Both MAE and RMSE decrease substantially as the training ratio increases from 5\% to 10\%, demonstrating that Graft can effectively adapt frozen TSFM representations to target-domain spatio-temporal patterns with limited supervision. Further increasing the training data yields diminishing improvements, suggesting that Graft captures major spatio-temporal dependencies with relatively few labeled samples. These results highlight the data efficiency of Graft in low-resource forecasting scenarios while maintaining stable improvements as more supervision becomes available.

\begin{table}[t]
	\centering
	\caption{Comparison of different adaptation strategies for the pre-trained Chronos-2 backbone.}
	\label{tab:finetuning_comparison}
	\setlength{\tabcolsep}{2.5pt}
	\renewcommand{\arraystretch}{0.9}
	\resizebox{\columnwidth}{!}{
		\begin{tabular}{llcccc}
			\toprule
			Dataset & Metric & Head-only & LoRA & Full Fine-tuning & Graft \\
			\midrule
			
			\multirow[c]{2}{*}{PEMS08}
			& MAE  & 46.47 & 41.81 & \underline{36.72} & \textbf{30.94} \\
			& RMSE & 68.93 & 65.67 & \underline{58.49} & \textbf{48.83} \\
			\midrule
			
			\multirow[c]{2}{*}{PEMS03}
			& MAE  & 40.71 & 36.98 & \underline{31.23} & \textbf{26.85} \\
			& RMSE & 62.40 & 60.52 & \underline{52.46} & \textbf{43.55} \\
			\midrule
			
			\multirow[c]{2}{*}{PEMS04}
			& MAE  & 57.19 & 53.83 & \underline{46.07} & \textbf{35.45} \\
			& RMSE & 84.48 & 80.77 & \underline{70.32} & \textbf{54.37} \\
			\midrule
			
			\multirow[c]{2}{*}{PEMS-BAY}
			& MAE  & 3.95 & 3.64 & \underline{3.39} & \textbf{2.86} \\
			& RMSE & 8.10 & 7.89 & \underline{6.97} & \textbf{6.21} \\
			
			\bottomrule
		\end{tabular}
	}
\end{table}

\noindent\textbf{Error Visualization.}
Fig.~\ref{fig:spatial_error_heatmap} visualizes the node-horizon forecasting errors of Chronos-2 zero-shot and Graft under the 10\% few-shot setting. For Chronos-2 zero-shot, the errors increase clearly as the prediction horizon becomes longer, and high-error regions are concentrated on a subset of sensors. In contrast, Graft substantially suppresses the high-error regions across all three datasets. The Graft heatmaps are consistently darker than the Chronos-2 zero-shot heatmaps, indicating lower node-wise MAE over most sensors and prediction horizons. These results demonstrate that the proposed lightweight graph adaptation framework can effectively inject graph-structured spatial information into the frozen TSFM with only limited downstream training data, thereby improving long-range forecasting accuracy.

\subsection{Efficiency Analysis}
\begin{figure}[t]
	\centering
	\includegraphics[width=\columnwidth]{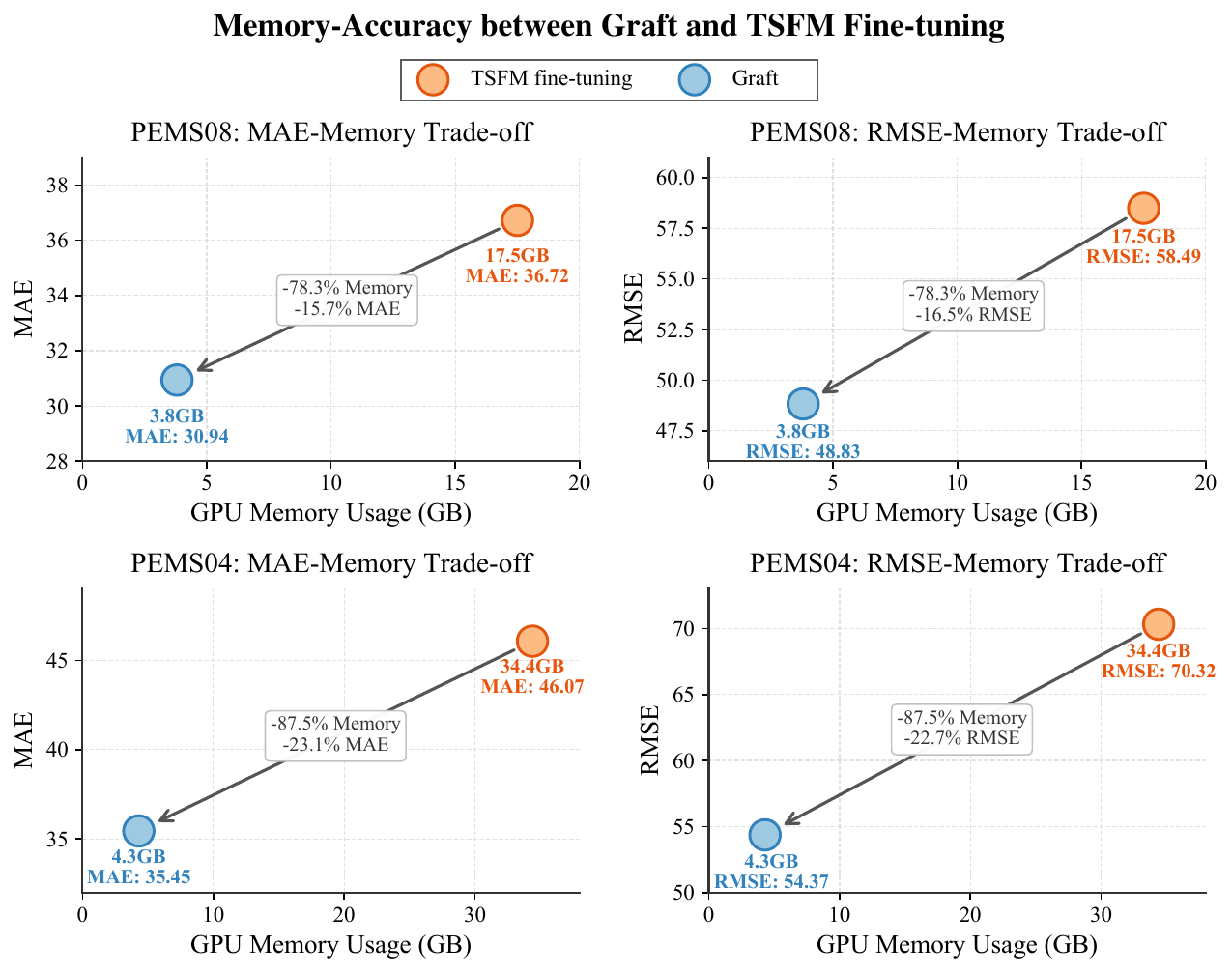}
	\caption{Memory-accuracy trade-off between Graft adaptation and full TSFM fine-tuning under the 10\% few-shot setting, taking Chronos-2 as an example. Memory usage is aggregated across the two GPUs.}
	\label{fig:memory_accuracy_tradeoff}
\end{figure}

Fig.~\ref{fig:memory_accuracy_tradeoff} compares the memory-accuracy trade-off between Graft and direct TSFM fine-tuning under the 10\% few-shot and 96-to-96 forecasting settings. Across both datasets, Graft consistently achieves higher forecasting accuracy while reducing GPU memory consumption by 78.3\%--87.5\%. These results demonstrate the efficiency and effectiveness of adapting frozen TSFMs through lightweight graph modules rather than full-model fine-tuning.

\begin{figure}[t]
	\centering
	\includegraphics[width=\columnwidth]{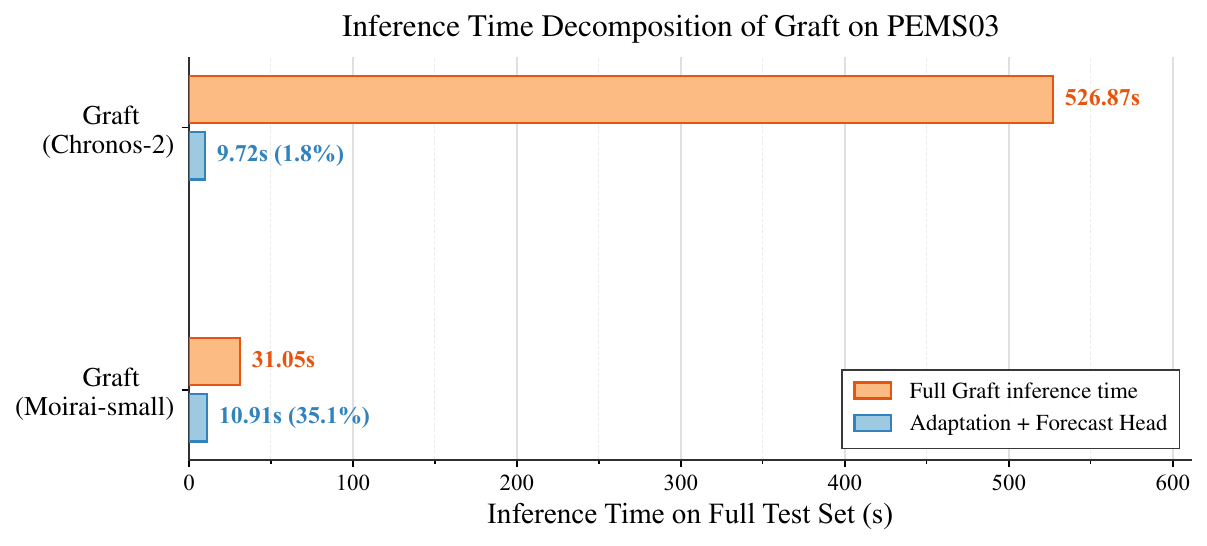}
	\caption{Inference time decomposition of Graft with different frozen TSFM backbones on PEMS03. All inference times denote the wall-clock latency of one complete evaluation pass over the test set.}
	\label{fig:inference_time_decomposition}
\end{figure}

Fig.~\ref{fig:inference_time_decomposition} presents the inference time decomposition of Graft with different frozen TSFM backbones on PEMS03, measured over one complete test-set evaluation pass. The results show that inference latency is primarily determined by the selected TSFM backbone. This suggests that Graft can effectively incorporate target-domain spatial dependencies with limited additional inference cost.

\begin{table}[htbp]
    \centering
    \small
    \setlength{\tabcolsep}{10pt}
    \renewcommand{\arraystretch}{0.8}
    \caption{Robustness of Graft across three random seeds under the 10\% few-shot and $96\rightarrow96$ forecasting setting with Chronos-2.}
    \label{tab:seed_stability}

    \begin{tabular}{@{}llcc@{}}
        \toprule
        Dataset & Run & MAE & RMSE \\
        \midrule

        \multirow[c]{4}{*}{PEMS03}
        & Seed 41 & 26.43 & 43.04 \\
        & Seed 42 & 26.85 & 43.55 \\
        & Seed 43 & 26.67 & 43.60 \\
        & Mean $\pm$ Std
        & $26.65 \pm 0.21$ & $43.40 \pm 0.31$ \\

        \midrule

        \multirow[c]{4}{*}{PEMS04}
        & Seed 41 & 34.34 & 53.41 \\
        & Seed 42 & 35.45 & 54.37 \\
        & Seed 43 & 35.22 & 55.10 \\
        & Mean $\pm$ Std
        & $35.00 \pm 0.59$ & $54.29 \pm 0.85$ \\

        \midrule

        \multirow[c]{4}{*}{PEMS08}
        & Seed 41 & 30.73 & 48.53 \\
        & Seed 42 & 30.94 & 48.83 \\
        & Seed 43 & 30.79 & 48.84 \\
        & Mean $\pm$ Std
        & $30.82 \pm 0.11$ & $48.73 \pm 0.18$ \\

        \bottomrule
    \end{tabular}
\end{table}

\begin{table*}[htbp]
    \centering
    \small
    \setlength{\tabcolsep}{4pt}
    \renewcommand{\arraystretch}{1.15}
    \caption{Ablation study results of Graft under the 96-to-96 forecasting setting.}
    \label{tab:ablation_96}

    \begin{tabular}{@{}lcccccccc@{}}
        \toprule
        \multirow{2}{*}{Model Variant}
        & \multicolumn{2}{c}{PEMS08}
        & \multicolumn{2}{c}{PEMS03}
        & \multicolumn{2}{c}{PEMS04}
        & \multicolumn{2}{c}{PEMS-BAY} \\
        \cmidrule(lr){2-3}
        \cmidrule(lr){4-5}
        \cmidrule(lr){6-7}
        \cmidrule(lr){8-9}
        & MAE & RMSE & MAE & RMSE
        & MAE & RMSE & MAE & RMSE \\
        \midrule
        Graft
        & \textbf{30.94} & \textbf{48.83}
        & \textbf{26.85} & \textbf{43.55}
        & \textbf{35.45} & \textbf{54.37}
        & \textbf{2.86} & \textbf{6.21} \\

        w/o TSFM Backbone
        & 34.27 & 53.02
        & 31.89 & 50.31
        & 41.74 & 59.16
        & 3.51 & 7.23 \\

        w/o CMGA
        & 34.18 & 52.22
        & 27.97 & 45.03
        & 38.58 & 58.66
        & 3.27 & 6.92 \\

        w/o graph align. \& fus.
        & 35.54 & 55.57
        & 34.76 & 56.46
        & 50.06 & 75.56
        & 3.35 & 7.32 \\

        w/ Attn.-adapter
        & 33.05 & 49.59
        & 30.69 & 49.89
        & 39.25 & 61.42
        & 3.86 & 8.07 \\
        \bottomrule
    \end{tabular}
\end{table*}

\subsection{Comparison of Fine-Tuning Strategies}
Table~\ref{tab:finetuning_comparison} compares Graft with representative fine-tuning strategies based on the pre-trained Chronos-2 backbone under the 10\% few-shot and 96-to-96 forecasting setting. Graft consistently achieves the best performance across all four datasets and evaluation metrics. Head-only fine-tuning yields the largest forecasting errors. LoRA \cite{b17} and full fine-tuning both adapt the temporal backbone to downstream data, but with different computational costs. LoRA introduces low-rank updates to a small subset of the TSFM parameters, resulting in a relatively low optimization cost, whereas full fine-tuning updates the entire TSFM backbone and therefore incurs the highest training and memory overhead. However, their adaptation remains limited to temporal representation adjustment, while Graft achieves consistently better performance by explicitly incorporating target-domain spatial dependencies into the latent forecast representations.

\subsection{Robustness Across Random Seeds}
\label{app:seed_stability}
To evaluate the robustness of Graft to training randomness, we repeat the 10\% few-shot experiments with Chronos-2 under the $96\rightarrow96$ setting using three random seeds (41, 42, and 43) on PEMS03, PEMS04, and PEMS08, while keeping all other configurations unchanged. As shown in Table~\ref{tab:seed_stability}, Graft exhibits consistently low performance variations across different seeds, with MAE and RMSE standard deviations below 0.6 and 0.9, respectively. These results indicate relatively low sensitivity to random initialization, providing additional evidence of the stability of Graft under limited downstream supervision.

\subsection{Ablation Studies}

Table~\ref{tab:ablation_96} reports the ablation results under the 10\% few-shot and 96-to-96 forecasting settings. The complete Graft consistently achieves the best performance across all datasets. Replacing CMGA with a vanilla attention adapter or removing it leads to performance degradation, demonstrating the importance of structured spatial refinement beyond generic attention for adapting frozen TSFM representations to target-domain spatial dependencies. Removing the TSFM backbone leads to consistent performance degradation across all four datasets, highlighting the importance of transferable temporal priors in the Graft framework.

The largest performance degradation occurs when graph token alignment and fusion are removed, with MAE increasing from 35.45 to 50.06 on PEMS04 and from 26.85 to 34.76 on PEMS03. Without these modules, the graph adaptation pathway loses direct access to fine-grained historical observations and their spatial dependencies, relying primarily on the frozen TSFM representations. In contrast, the complete Graft explicitly integrates target-domain spatio-temporal information from historical observations, graph topology, and node attributes with the transferable temporal priors of the frozen TSFM. These results highlight the critical role of graph token alignment and fusion in realizing the Graft paradigm.

\section{Conclusion}
We presented Graft, a framework that integrates lightweight graph adaptation
into frozen TSFMs for downstream spatio-temporal forecasting. By keeping the TSFM encoder and its native forecasting head frozen, Graft reuses transferable temporal priors while learning lightweight target-domain graph adaptation with limited supervision. Experiments on seven spatio-temporal forecasting benchmarks show strong few-shot performance across different frozen backbones, together with favorable memory--accuracy trade-offs relative to direct TSFM fine-tuning. Additional anomaly detection experiments suggest that the same graph adaptation architecture can be applied to different relational structures and downstream objectives, extending its applicability beyond spatial forecasting. These results support lightweight graph adaptation as an effective way to extend frozen TSFMs to graph-structured temporal tasks.

\section*{Acknowledgment}
This work was supported by the Chengdu Key R\&D Support Program Project under Grant 2026-YF08-00330-GX, in part by the National Natural Science Foundation of China under Grant 72690573 for the subproject entitled ``People-Centered Digital and Intelligent Urban Governance Platform and Governance Model Verification'', in part by the Major Science and Technology Projects in Sichuan Province under Grant 2024ZDZX0012, in part by the Joint Fund of the National Natural Science Foundation of China under Grant U2468207, in part by the National Natural Science Foundation of China under Grants 62276215, 72242106, and 62576295, and in part by the National Natural Science Youth Fund Project under Grant 62502028.


\begin{thebibliography}{99}
\bibitem{b1}
Y.~Li, R.~Yu, C.~Shahabi, and Y.~Liu,
``Diffusion convolutional recurrent neural network: Data-driven traffic forecasting,''
in \emph{Proc. 6th Int. Conf. Learn. Representations}, 2018.

\bibitem{b2}
J.~Zhang, Y.~Zheng, and D.~Qi,
``Deep spatio-temporal residual networks for citywide crowd flows prediction,''
in \emph{Proc. 31st AAAI Conf. Artif. Intell.}, 2017, pp.~1655--1661.

\bibitem{b3}
Y.~Liang \emph{et~al.},
``Foundation models for spatio-temporal data science: A tutorial and survey,''
in \emph{Proc. 31st ACM SIGKDD Conf. Knowl. Discov. Data Min.}, vol.~2, 2025, pp.~6063--6073.

\bibitem{b4}
Y.~Liang \emph{et~al.},
``Foundation models for time series analysis: A tutorial and survey,''
in \emph{Proc. 30th ACM SIGKDD Conf. Knowl. Discov. Data Min.}, 2024, pp.~6555--6565.

\bibitem{b5}
Y.~Yuan, J.~Ding, J.~Feng, D.~Jin, and Y.~Li,
``UniST: A prompt-empowered universal model for urban spatio-temporal prediction,''
in \emph{Proc. 30th ACM SIGKDD Conf. Knowl. Discov. Data Min.}, 2024, pp.~4095--4106.

\bibitem{b6}
Z.~Li, L.~Xia, L.~Shi, Y.~Xu, D.~Yin, and C.~Huang,
``Open spatio-temporal foundation models for traffic prediction,''
\emph{ACM Trans. Intell. Syst. Technol.}, early access, Oct.~28, 2025, Art.~no.~3773912.

\bibitem{b7}
S.~Zhong \emph{et~al.},
``Learning to factorize spatio-temporal foundation models,''
in \emph{Adv. Neural Inf. Process. Syst.}, vol.~38, 2025, pp.~98047--98075.

\bibitem{b8}
S.~Zhong \emph{et~al.},
``Learning to factorize and adapt: A versatile approach toward universal spatio-temporal foundation models,''
2026, arXiv:2601.12083.

\bibitem{b9}
A.~F.~Ansari \emph{et~al.},
``Chronos: Learning the language of time series,''
\emph{Trans. Mach. Learn. Res.}, Oct. 2024.

\bibitem{b10}
A.~Das, W.~Kong, R.~Sen, and Y.~Zhou,
``A decoder-only foundation model for time-series forecasting,''
in \emph{Proc. 41st Int. Conf. Mach. Learn.}, 2024, pp.~10148--10167.

\bibitem{b11}
K.~Rasul \emph{et~al.},
``Lag-Llama: Towards foundation models for probabilistic time series forecasting,''
2023, arXiv:2310.08278.

\bibitem{b12}
G.~Woo, C.~Liu, A.~Kumar, C.~Xiong, S.~Savarese, and D.~Sahoo,
``Unified training of universal time series forecasting transformers,''
in \emph{Proc. 41st Int. Conf. Mach. Learn.}, 2024, pp.~53140--53164.

\bibitem{b13}
M.~Goswami, K.~Szafer, A.~Choudhry, Y.~Cai, S.~Li, and A.~Dubrawski,
``MOMENT: A family of open time-series foundation models,''
in \emph{Proc. 41st Int. Conf. Mach. Learn.}, 2024, pp.~16115--16152.

\bibitem{b14}
Y.~Liu, H.~Zhang, C.~Li, X.~Huang, J.~Wang, and M.~Long,
``Timer: Generative pre-trained transformers are large time series models,''
in \emph{Proc. 41st Int. Conf. Mach. Learn.}, 2024, pp.~32369--32399.

\bibitem{b15}
M.~Jin \emph{et~al.},
``Time-LLM: Time series forecasting by reprogramming large language models,''
in \emph{Proc. 12th Int. Conf. Learn. Representations}, 2024.

\bibitem{b16}
N.~Houlsby \emph{et~al.},
``Parameter-efficient transfer learning for NLP,''
in \emph{Proc. 36th Int. Conf. Mach. Learn.}, 2019, pp.~2790--2799.

\bibitem{b22}
B.~Yu, H.~Yin, and Z.~Zhu,
``Spatio-temporal graph convolutional networks: A deep learning framework for traffic forecasting,''
in \emph{Proc. 27th Int. Joint Conf. Artif. Intell.}, 2018, pp.~3634--3640.

\bibitem{b23}
Z.~Wu, S.~Pan, G.~Long, J.~Jiang, and C.~Zhang,
``Graph WaveNet for deep spatial-temporal graph modeling,''
in \emph{Proc. 28th Int. Joint Conf. Artif. Intell.}, 2019, pp.~1907--1913.

\bibitem{b24}
L.~Bai, L.~Yao, C.~Li, X.~Wang, and C.~Wang,
``Adaptive graph convolutional recurrent network for traffic forecasting,''
in \emph{Adv. Neural Inf. Process. Syst.}, vol.~33, 2020, pp.~17804--17815.

\bibitem{b25}
Z.~Wu, S.~Pan, G.~Long, J.~Jiang, X.~Chang, and C.~Zhang,
``Connecting the dots: Multivariate time series forecasting with graph neural networks,''
in \emph{Proc. 26th ACM SIGKDD Int. Conf. Knowl. Discov. Data Min.}, 2020, pp.~753--763.

\bibitem{b26}
J.~Jiang, C.~Han, W.~X.~Zhao, and J.~Wang,
``PDFormer: Propagation delay-aware dynamic long-range transformer for traffic flow prediction,''
in \emph{Proc. 37th AAAI Conf. Artif. Intell.}, 2023, pp.~4365--4373.

\bibitem{b27}
H.~Liu \emph{et~al.},
``Spatio-temporal adaptive embedding makes vanilla transformer SOTA for traffic forecasting,''
in \emph{Proc. 32nd ACM Int. Conf. Inf. Knowl. Manage.}, 2023, pp.~4125--4129.

\bibitem{b61}
L.~Zhu \emph{et~al.},
``Graph convolutional networks combining dynamic aggregation of adjacency information for traffic flow prediction,''
\emph{IEEE Trans. Knowl. Data Eng.}, vol.~38, no.~10, pp.~6672--6686, Oct. 2026.

\bibitem{b62}
X.~Li, F.~Teng, T.~Li, and Q.~Duan,
``Preference guided meta-learning for cross domain time series forecasting,''
\emph{IEEE Trans. Knowl. Data Eng.}, vol.~38, no.~4, pp.~2366--2379, Apr. 2026.

\bibitem{b28}
Z.~Shao, Z.~Zhang, F.~Wang, and Y.~Xu,
``Pre-training enhanced spatial-temporal graph neural network for multivariate time series forecasting,''
in \emph{Proc. 28th ACM SIGKDD Conf. Knowl. Discov. Data Min.}, 2022, pp.~1567--1577.

\bibitem{b59}
A.~Liu and Y.~Zhang,
``CrossST: An efficient pre-training framework for cross-district pattern generalization in urban spatio-temporal forecasting,''
in \emph{Proc. 41st IEEE Int. Conf. Data Eng.}, 2025, pp.~2935--2948.

\bibitem{b18}
T.~N.~Kipf and M.~Welling,
``Semi-supervised classification with graph convolutional networks,''
in \emph{Proc. 5th Int. Conf. Learn. Representations}, 2017.

\bibitem{b29}
S.~Guo, Y.~Lin, H.~Wan, X.~Li, and G.~Cong,
``Learning dynamics and heterogeneity of spatial-temporal graph data for traffic forecasting,''
\emph{IEEE Trans. Knowl. Data Eng.}, vol.~34, no.~11, pp.~5415--5428, Nov. 2022.

\bibitem{b30}
Z.~Li \emph{et~al.},
``UrbanGPT: Spatio-temporal large language models,''
in \emph{Proc. 30th ACM SIGKDD Conf. Knowl. Discov. Data Min.}, 2024, pp.~5351--5362.

\bibitem{b44}
Y.~Su, Y.~Zhao, C.~Niu, R.~Liu, W.~Sun, and D.~Pei,
``Robust anomaly detection for multivariate time series through stochastic recurrent neural network,''
in \emph{Proc. 25th ACM SIGKDD Int. Conf. Knowl. Discov. Data Min.}, 2019, pp.~2828--2837.

\bibitem{b45}
J.~Goh, S.~Adepu, K.~N.~Junejo, and A.~Mathur,
``A dataset to support research in the design of secure water treatment systems,''
in \emph{Proc. 11th Int. Conf. Crit. Inf. Infrastruct. Secur. (CRITIS 2016)}, 2017, pp.~88--99.

\bibitem{b46}
C.~M.~Ahmed, V.~R.~Palleti, and A.~P.~Mathur,
``WADI: A water distribution testbed for research in the design of secure cyber physical systems,''
in \emph{Proc. 3rd Int. Workshop Cyber-Phys. Syst. Smart Water Netw.}, 2017, pp.~25--28.

\bibitem{b47}
A.~Abdulaal, Z.~Liu, and T.~Lancewicki,
``Practical approach to asynchronous multivariate time series anomaly detection and localization,''
in \emph{Proc. 27th ACM SIGKDD Conf. Knowl. Discov. Data Min.}, 2021, pp.~2485--2494.

\bibitem{b32}
H.~Zhou \emph{et~al.},
``Informer: Beyond efficient transformer for long sequence time-series forecasting,''
in \emph{Proc. 35th AAAI Conf. Artif. Intell.}, 2021, pp.~11106--11115.

\bibitem{b60}
H.~Wu, J.~Xu, J.~Wang, and M.~Long,
``Autoformer: Decomposition transformers with auto-correlation for long-term series forecasting,''
in \emph{Adv. Neural Inf. Process. Syst.}, vol.~34, 2021, pp.~22419--22430.

\bibitem{b58}
Z.~Shao \emph{et~al.},
``Exploring progress in multivariate time series forecasting: Comprehensive benchmarking and heterogeneity analysis,''
\emph{IEEE Trans. Knowl. Data Eng.}, vol.~37, no.~1, pp.~291--305, Jan. 2025.

\bibitem{b33}
T.~Zhou, Z.~Ma, Q.~Wen, X.~Wang, L.~Sun, and R.~Jin,
``FEDformer: Frequency enhanced decomposed transformer for long-term series forecasting,''
in \emph{Proc. 39th Int. Conf. Mach. Learn.}, 2022, pp.~27268--27286.

\bibitem{b34}
A.~Zeng, M.~Chen, L.~Zhang, and Q.~Xu,
``Are transformers effective for time series forecasting?''
in \emph{Proc. 37th AAAI Conf. Artif. Intell.}, 2023, pp.~11121--11128.

\bibitem{b35}
Y.~Nie, N.~H.~Nguyen, P.~Sinthong, and J.~Kalagnanam,
``A time series is worth 64 words: Long-term forecasting with transformers,''
in \emph{Proc. 11th Int. Conf. Learn. Representations}, 2023.

\bibitem{b36}
S.~Wang \emph{et~al.},
``TimeMixer: Decomposable multiscale mixing for time series forecasting,''
in \emph{Proc. 12th Int. Conf. Learn. Representations}, 2024.

\bibitem{b37}
Z.~Shao, Z.~Zhang, F.~Wang, W.~Wei, and Y.~Xu,
``Spatial-temporal identity: A simple yet effective baseline for multivariate time series forecasting,''
in \emph{Proc. 31st ACM Int. Conf. Inf. Knowl. Manage.}, 2022, pp.~4454--4458.

\bibitem{b38}
J.~Han, W.~Zhang, H.~Liu, T.~Tao, N.~Tan, and H.~Xiong,
``BigST: Linear complexity spatio-temporal graph neural network for traffic forecasting on large-scale road networks,''
\emph{Proc. VLDB Endow.}, vol.~17, no.~5, pp.~1081--1090, Jan. 2024.

\bibitem{b39}
Y.~Wang \emph{et~al.},
``Towards a general time series forecasting model with unified representation and adaptive transfer,''
in \emph{Proc. 42nd Int. Conf. Mach. Learn.}, 2025, pp.~64127--64151.

\bibitem{b48}
B.~Zong \emph{et~al.},
``Deep autoencoding Gaussian mixture model for unsupervised anomaly detection,''
in \emph{Proc. 6th Int. Conf. Learn. Representations}, 2018.

\bibitem{b49}
Y.~Zhang, Y.~Chen, J.~Wang, and Z.~Pan,
``Unsupervised deep anomaly detection for multi-sensor time-series signals,''
\emph{IEEE Trans. Knowl. Data Eng.}, vol.~35, no.~2, pp.~2118--2132, Feb. 2023.

\bibitem{b50}
J.~Audibert, P.~Michiardi, F.~Guyard, S.~Marti, and M.~A.~Zuluaga,
``USAD: Unsupervised anomaly detection on multivariate time series,''
in \emph{Proc. 26th ACM SIGKDD Int. Conf. Knowl. Discov. Data Min.}, 2020, pp.~3395--3404.

\bibitem{b41}
A.~Deng and B.~Hooi,
``Graph neural network-based anomaly detection in multivariate time series,''
in \emph{Proc. 35th AAAI Conf. Artif. Intell.}, 2021, pp.~4027--4035.

\bibitem{b52}
C.~Zhang \emph{et~al.},
``A deep neural network for unsupervised anomaly detection and diagnosis in multivariate time series data,''
in \emph{Proc. 33rd AAAI Conf. Artif. Intell.}, 2019, pp.~1409--1416.

\bibitem{b53}
S.~Tuli, G.~Casale, and N.~R.~Jennings,
``TranAD: Deep transformer networks for anomaly detection in multivariate time series data,''
\emph{Proc. VLDB Endow.}, vol.~15, no.~6, pp.~1201--1214, Feb. 2022.

\bibitem{b54}
D.~Li, D.~Chen, B.~Jin, L.~Shi, J.~Goh, and S.-K.~Ng,
``MAD-GAN: Multivariate anomaly detection for time series data with generative adversarial networks,''
in \emph{Proc. 28th Int. Conf. Artif. Neural Netw. (ICANN)}, 2019, pp.~703--716.

\bibitem{b55}
H.~Wu, T.~Hu, Y.~Liu, H.~Zhou, J.~Wang, and M.~Long,
``TimesNet: Temporal 2D-variation modeling for general time series analysis,''
in \emph{Proc. 11th Int. Conf. Learn. Representations}, 2023.

\bibitem{b56}
Z.~Z.~Darban, G.~I.~Webb, S.~Pan, C.~C.~Aggarwal, and M.~Salehi,
``CARLA: Self-supervised contrastive representation learning for time series anomaly detection,''
\emph{Pattern Recognit.}, vol.~157, Jan. 2025, Art.~no.~110874.

\bibitem{b57}
X.~Wu \emph{et~al.},
``CATCH: Channel-aware multivariate time series anomaly detection via frequency patching,''
in \emph{Proc. 13th Int. Conf. Learn. Representations}, 2025.

\bibitem{b31}
A.~F.~Ansari \emph{et~al.},
``Chronos-2: From univariate to universal forecasting,''
2025, arXiv:2510.15821.

\bibitem{b40}
Z.~Shao \emph{et~al.},
``Decoupled dynamic spatial-temporal graph neural network for traffic forecasting,''
\emph{Proc. VLDB Endow.}, vol.~15, no.~11, pp.~2733--2746, Jul. 2022.

\bibitem{b42}
K.~Xu, Y.~Li, Y.~Li, L.~Xu, R.~Li, and Z.~Dong,
``Masked graph neural networks for unsupervised anomaly detection in multivariate time series,''
\emph{Sensors}, vol.~23, no.~17, Sep. 2023, Art.~no.~7552.

\bibitem{b43}
C.~Qiao, X.~Fu, Z.~Chen, and L.~Pan,
``Multi-entity time series anomaly detection method based on graph attention and cross-correlation analysis,''
\emph{Expert Syst. Appl.}, vol.~307, Apr. 2026, Art.~no.~130996.

\bibitem{b17}
E.~J.~Hu \emph{et~al.},
``LoRA: Low-rank adaptation of large language models,''
in \emph{Proc. 10th Int. Conf. Learn. Representations}, 2022.
\end{thebibliography}
\end{document}